\documentclass{article}
\usepackage{iclr2027_conference,times}
\usepackage[T1]{fontenc}
\usepackage{amsmath,amssymb,amsthm,mathtools}
\usepackage{graphicx,booktabs,array,microtype,xcolor}
\usepackage[hypertexnames=false]{hyperref}
\usepackage{url}
\definecolor{ink}{HTML}{183153}
\definecolor{teal}{HTML}{087E8B}
\hypersetup{colorlinks=true,linkcolor=ink,citecolor=teal,urlcolor=teal,pdfauthor={Shunxing Fan and Jiji Zhang},pdftitle={Characterizing Constructive Causal Abstraction via Intervention Composition}}
\newcommand{\R}{\mathbb R}
\newcommand{\cX}{\mathcal X}
\newcommand{\cY}{\mathcal Y}

\newcommand{\Itau}{\mathcal I_L^\tau}
\newcommand{\Jtau}{\mathcal J_\tau}
\newcommand{\Jrel}{\mathcal J_\tau^{\mathrm{rel}}}
\newcommand{\wt}{\omega_\tau}
\DeclareMathOperator{\supp}{supp}
\DeclareMathOperator{\Rel}{Rel}
\DeclareMathOperator{\pa}{pa}
\DeclareMathOperator{\rank}{rank}
\newtheorem{theorem}{Theorem}
\newtheorem{proposition}[theorem]{Proposition}
\newtheorem{domainproposition}{Proposition}[section]
\newtheorem{corollary}[theorem]{Corollary}
\newtheorem{lemma}{Lemma}[section]
\theoremstyle{definition}
\newtheorem{definition}{Definition}[section]

\newtheorem{example}[definition]{Example}
\newcommand{\proofref}[1]{\hfill\textnormal{\small(Proof: Appendix~\ref{#1}.)}}
\title{Characterizing Constructive Causal\\Abstraction via Intervention Composition}
\author{Shunxing Fan \qquad Jiji Zhang\\
The Chinese University of Hong Kong}
\iclrfinalcopy
\begin{document}
\maketitle
\lhead{}
\renewcommand{\headrulewidth}{0pt}

\begin{abstract}
Causal abstraction relates causal models across levels of description. Constructive abstractions are widely used and provide useful structural properties. Beckers and Halpern conjectured that strong $\tau$-abstraction would imply constructivity under minor technical conditions. Existing positive results concern linear structural causal models under additional assumptions. We address the general case. First, a fixed edgeless low-level model admits strong abstractions with arbitrary high-level DAGs, even with analytic mechanisms, independent full-support noise, and a full-rank abstraction mapping. Second, for strong $\tau$-abstractions, preservation of intervention composition on the full canonical domain is sufficient for constructivity. This condition is stronger than constructivity of the mapping: natural aggregations admit canonical interventions that violate composition preservation. Such interventions also cause failures in published abstraction results. We restrict the low-level domain while preserving every realizable high-level intervention. For a surjective mapping with full high-level intervention coverage, composition preservation on either restricted domain is then equivalent to constructivity. Finally, a controlled nonlinear learning experiment uses composition constraints to improve prediction over unregularized learning when input correlations change.
\end{abstract}

\begin{figure}[!ht]
\centering
\includegraphics[width=.90\linewidth]{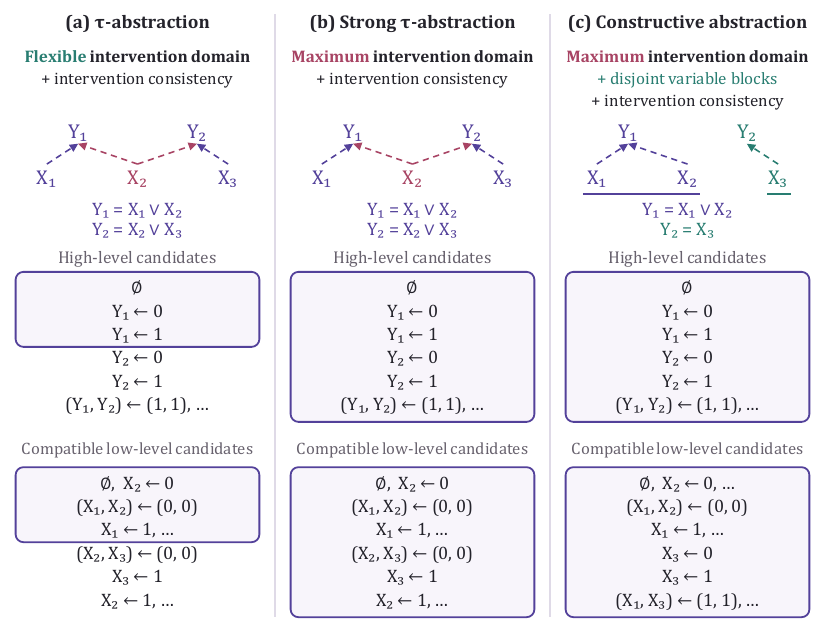}
\caption{\textbf{Basic notions of causal abstraction.} Dashed arrows show dependence in $\tau$, and shaded boxes mark the intervention domains. (a) $\tau$-abstraction permits restricted domains. (b) Strong $\tau$-abstraction uses the full canonical domain and covers all high-level interventions. (c) Constructive $\tau$-abstraction additionally requires disjoint variable blocks. All three require intervention consistency.}
\label{fig:overview}
\end{figure}

\section{Introduction}
Causal abstraction studies how high-level and low-level structural causal models (SCMs) should correspond under interventions. \citet{rubenstein2017causal} introduced exact transformations between probabilistic causal models. \citet{beckers2019abstracting} developed the notions of $\tau$-abstraction, strong $\tau$-abstraction, and constructive $\tau$-abstraction, each adding requirements to the previous one. In particular, constructivity requires different high-level variables to depend on disjoint groups of low-level variables. This requirement is philosophically well motivated, since variables with overlapping ontological bases may fail to represent genuinely distinct causal factors. 

It has also been frequently adopted in recent work. Constructive abstraction and its distributed extensions now provide a basis for neural explanations, intervention-based training, and analyses of neural representations \citep{geiger2021causal,geiger2022inducing,JMLR:v26:23-0058,NEURIPS2025_dbb98528}. Beyond mechanistic interpretability, constructive mappings are used in causal inference across levels and in learning abstractions from data \citep{xia2024neural,xia2025causal,d2025causal}. They also help relate structural and potential-outcome models \citep{ibeling2023comparing}. Their model classes or alignments assume a partition, sometimes in transformed coordinates, while their intervention domains and consistency requirements differ. Their use of this structure makes it important to understand when constructivity follows from more basic intervention requirements. 

\citet{beckers2019abstracting} conjectured that strong abstraction
would imply constructivity under minor technical conditions.
For linear SCMs and a linear abstraction mapping, \citet[Corollary~1]{massidda2024learning} derive constructivity from strong abstraction under the assumptions of faithfulness, causal sufficiency, and no cancellation through the abstraction mapping. We revisit Beckers and Halpern's conjecture beyond the linear setting through three questions: \emph{(i) Does strong $\tau$-abstraction imply constructivity under natural regularity conditions? (ii) What property of the canonical intervention mapping forces constructivity? (iii) On which intervention domain is this property also necessary for constructivity?} We address these questions in a general, non-parametric setting.

Even with analytic mechanisms, independent full-support noise, and a full-rank abstraction mapping, a fixed edgeless low-level SCM admits a strong abstraction with every high-level DAG (Theorem~\ref{thm:universality}). Thus these regularity conditions allow non-constructive strong abstractions.

Given an abstraction mapping $\tau$, we next ask whether its intervention mapping preserves composition \citep{lorenz2026causal}. That is, does the image of a composite low-level intervention equal the composition of the high-level images of its components? A strong $\tau$-abstraction whose canonical intervention mapping preserves composition is constructive (Theorem~\ref{thm:rigidity}).

Constructivity of the abstraction mapping alone does not imply composition preservation on the full canonical intervention domain. Moreover, requiring model consistency on this full domain can exclude natural aggregations before composition is considered. For example, let $S=X_1+X_2$ over $\R$. Intervening on $X_1$ alone leaves the range of $S$ still equal to $\R$, so this low-level intervention corresponds to an empty high-level intervention. But in a simple SCM where $X_1$ and $X_2$ are both roots, changing $X_1$ changes the realized sum. The model therefore fails full-domain $\tau$-abstraction consistency. \citet[Example~3.15]{beckers2019abstracting} identify a similar example. 

We therefore consider two smaller domains, $\Jtau$ and $\Jrel$. On these domains, a relevant low-level variable may be fixed only when one of its high-level dependents is intervened on. (The difference between the two is that $\Jtau$ but not $\Jrel$ permits fixing variables ignored by $\tau$.) Both domains preserve every high-level intervention realizable by the full domain (Equation~\ref{eq:coverage}). In this sense, the low-level interventions we exclude are redundant anyway.

These restrictions have three benefits. First, sums, averages, and other natural aggregations can satisfy interventional consistency on these domains. Second, the restrictions clarify the intervention domains of existing results.

Third, on either restricted domain, composition preservation is equivalent to constructivity if $\tau$ is surjective and all high-level interventions are covered (Theorem~\ref{thm:equivalence}). Corollary~\ref{cor:restricted-abstraction} applies this result to $\tau$-abstractions whose consistency is checked on that domain, characterizing constructivity of their abstraction mappings.

We also use composition equalities as training constraints for a nonlinear abstraction mapping. A controlled experiment tests prediction after input correlations change and compares these constraints with ordinary regularization and a constructive architecture.

\section{Preliminaries}\label{sec:setting}
We assume familiarity with the SCM framework. Let $M_L$ and $M_H$ be acyclic SCMs with finite sets of endogenous variables $V_L=\{X_1,\ldots,X_n\}$ and $V_H=\{Y_1,\ldots,Y_m\}$. Their state spaces are the full Cartesian products $\cX=\prod_{r=1}^n\cX_r$ and $\cY=\prod_{j=1}^m\cY_j$, with $|\cY_j|\ge2$. Dependence is evaluated on these full state spaces, including unobserved states. We write $[d]=\{1,\ldots,d\}$ and identify variables with their indices. Definitions~\ref{def:intervention}--\ref{def:strong} follow \citet{beckers2019abstracting}, with minor notation changes.

\begin{definition}[Hard interventions]\label{def:intervention}
A hard intervention $i=(S\leftarrow s)$, with support $\supp(i)=S$, replaces the equations for the variables in $S$ by constants. We write explicit joint assignments as $(X_1,X_2)\leftarrow(x_1,x_2)$ and single-variable assignments as $X_r\leftarrow x_r$. Given a context $e$ (an assignment to the exogenous or noise variables), we write $M_L^i(e)$ for the resulting solution in that context.
\end{definition}

\begin{definition}[Canonical intervention mapping]\label{def:canonical}
For $i=(S\leftarrow s)$, let its \emph{state cylinder} be $\operatorname{Rst}(V_L,i)=\operatorname{Rst}(V_L,S\leftarrow s):=\{x\in\cX:x|_S=s\}$; define $\operatorname{Rst}(V_H,j)$ likewise. Here the second Rst argument is an intervention. The coordinates in $S$ have their assigned values, while all other coordinates are unrestricted. A surjective abstraction mapping $\tau:\cX\to\cY$ defines the canonical intervention mapping by
\begin{equation}
 \wt(i)=j\ \Longleftrightarrow\
 \tau(\operatorname{Rst}(V_L,i))=\operatorname{Rst}(V_H,j),\qquad
 \Itau=\operatorname{dom}\wt .\label{eq:canonical}
\end{equation}
\end{definition}
Here, ``canonical'' means that $\wt$ and its domain are determined by $\tau$ through the set equality in Equation~\eqref{eq:canonical}, independently of the SCM mechanisms.

We next define $\tau$-abstraction, strong $\tau$-abstraction, and constructivity of the abstraction mapping (Figure~\ref{fig:overview}).

\begin{definition}[$\tau$-abstraction]\label{def:abstraction}
For allowed domains $D\subseteq\Itau$ and $\mathcal I_H$, $(M_H,\mathcal I_H)$ is a $\tau$-abstraction of $(M_L,D)$ if $\mathcal I_H=\wt(D)$ and one surjective context map $\tau_{\mathcal U}$ satisfies
\begin{equation}
 \tau\bigl(M_L^i(e)\bigr)=M_H^{\wt(i)}\bigl(\tau_{\mathcal U}(e)\bigr)
 \quad\text{for every allowed }i\text{ and every }e.\label{eq:consistency}
\end{equation}
\end{definition}

\begin{definition}[Strong $\tau$-abstraction]\label{def:strong}
A strong $\tau$-abstraction is a $\tau$-abstraction with $D=\Itau$ and $\mathcal I_H=\mathcal I_H^*$, the set of all high-level hard interventions.
\end{definition}
We call Equation~\eqref{eq:consistency} holding on the entire canonical domain $D=\Itau$ \emph{full-domain consistency}.

\begin{definition}[Constructive abstraction mappings]\label{def:constructive}
A low-level variable $X_r$ is \emph{relevant} to $\tau_j$ if changing only $x_r$ can change $\tau_j(x)$. Let $R_j=\Rel(\tau_j)$ collect these indices. We call $\tau$ \emph{constructive} if $R_j\cap R_k=\varnothing$ for all $j\ne k$.
\end{definition}
In \citet[Definition~3.17]{beckers2019abstracting}, constructive $\tau$-abstraction is strong $\tau$-abstraction plus constructivity. We isolate constructivity and specify the intervention domain separately.

\begin{definition}[Intervention composition]\label{def:composition}
The composition $i\circ k$ applies $k$ first and $i$ second. Assignments from $k$ remain in place unless $i$ assigns the same variable, in which case the value from $i$ is used. For a domain $D\subseteq\Itau$, define
\begin{equation}
 \operatorname{Comp}_D:\qquad i\circ k\in D,\qquad
 \wt(i\circ k)=\wt(i)\circ\wt(k)\quad(\forall i,k\in D).\label{eq:comp}
\end{equation}
Note that closure under composition is part of the requirement.
\end{definition}

\begin{samepage}
\section{When strong abstraction implies constructivity}\label{sec:universality}
\begin{theorem}[One edgeless model, every DAG]\label{thm:universality}
For every $m\ge1$, there is one edgeless SCM $M_{L,m}$ on $2m$ real variables such that every DAG $G$ on $m$ nodes is the graph of a strong $\tau_G$-abstraction $M_{H,G}$ of $M_{L,m}$. Whenever $G$ contains an edge, $\tau_G$ is non-constructive.
\end{theorem}
\end{samepage}
\begin{figure}[!ht]
\centering
\includegraphics[width=0.80\linewidth]{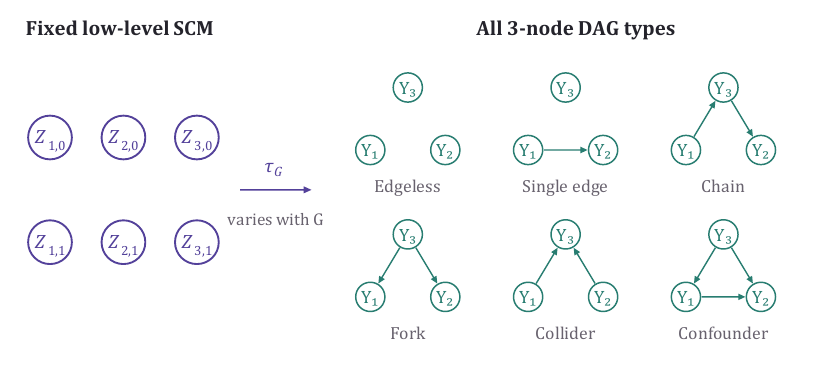}
\caption{\textbf{One edgeless low-level model admits every high-level DAG.} The six independent low-level variables are fixed. Varying $\tau_G$ yields a strong abstraction for every three-node DAG, shown here up to relabeling (Theorem~\ref{thm:universality}).}
\label{fig:universality}
\end{figure}

\paragraph{Construction.}
Figure~\ref{fig:universality} illustrates the case $m=3$. Before choosing $G$, fix $M_{L,m}$ by $Z_{j,s}=E_{j,s}$ with independent standard Gaussian noise variables. For any DAG $G$ on $[m]$, define $M_{H,G}$ in topological order: each $Y_j$ is a function of its parents in $G$ and the noise pair $(E_{j,0},E_{j,1})$. These functions depend on every specified parent, while equal noise inputs $(a,a)$ give $Y_j=a$ for all parent values. The abstraction mapping $\tau_G$ uses the same recursion with each noise pair replaced by the low-level state pair $(z_{j,0},z_{j,1})$.

Thus assigning $(Z_{j,0},Z_{j,1})\leftarrow(a,a)$ implements $Y_j\leftarrow a$, and doing so for any set of nodes realizes every high-level intervention. Appendix~\ref{app:universality} gives the explicit functions and proves consistency for every intervention in $\Itau$. For any edge $r\to j$, the low-level pair for $r$ affects both $(\tau_G)_r$ and $(\tau_G)_j$, so $\tau_G$ is non-constructive.

Both models have real-analytic mechanisms and independent full-support noise blocks. The mapping $\tau_G:\R^{2m}\twoheadrightarrow\R^m$ is real analytic and has Jacobian rank $m$ everywhere. These regularity conditions therefore do not make strong abstraction imply constructivity.

\begingroup
\citet{massidda2024learning} obtain constructivity in the linear setting under their standing assumptions, including no cancellation in $\tau\circ M_L$. Appendix~\ref{app:no-cancellation} explores a nonlinear sufficient condition combining interventional consistency, Condition~E, and preservation of relevant private-noise effects. Although no-cancellation has a genericity motivation in freely parameterized linear models, these nonlinear requirements impose substantive restrictions on mechanisms and interventions. They provide a distinct route to constructivity. We focus on Comp because it yields a necessary-and-sufficient algebraic characterization on the restricted domains of Section~\ref{sec:domain}. Appendix~\ref{app:no-cancellation} also examines a conditional no-cancellation equivalence.\par
\endgroup

\begin{theorem}[Composition forces constructivity]\label{thm:rigidity}
If $M_H$ is a strong $\tau$-abstraction of $M_L$ and $\operatorname{Comp}_{\Itau}$ holds, then $R_j\cap R_k=\varnothing$ for $j\ne k$.
\end{theorem}

\noindent\textit{Proof sketch.} Suppose a low-level intervention assigns a variable relevant to $\tau_k$, but its high-level image leaves $Y_k$ unassigned. Choose two low-level states that differ only in that variable and have different $\tau_k$ values. Assigning all low-level variables to either state and then applying the intervention gives identical low-level assignments. The resulting low-level states have the same image under $\tau$ and hence determine the same high-level assignment. Yet the high-level compositions retain different assignments to $Y_k$. Composition preservation excludes this possibility. Thus, whenever $\omega_\tau(i)$ leaves $Y_k$ unassigned, we must have $\supp(i)\cap R_k=\varnothing$. Full intervention coverage then forces disjoint relevant sets.

Example~\ref{ex:overlapping-sums} gives a simpler, concrete illustration of why composition rules out overlapping relevant sets. The proof is in Appendix~\ref{app:proof-rigidity}.

\section{Characterizing constructivity on restricted intervention domains}\label{sec:domain}

The previous result concerns the full canonical intervention domain, as required by strong $\tau$-abstraction. In this section, we show that there are good reasons to restrict this domain and that, once it is restricted properly, the sufficient condition for constructivity becomes an exact characterization.

\subsection{Restricting the intervention domain}\label{sec:domain-restriction}
\textbf{Why is it reasonable to restrict the intervention domain?} 

In the definition of \citet{beckers2019abstracting}, a constructive $\tau$-abstraction must also be a strong $\tau$-abstraction. It therefore requires consistency on the full canonical intervention domain. This requirement can exclude natural aggregations before composition is considered. For example, Proposition~\ref{prop:affine-consistency} shows that the mapping $\tau(x_1,x_2)=x_1+x_2$ on $\R^2$ cannot define a strong $\tau$-abstraction between acyclic SCMs.

\citet[Example~3.15]{beckers2019abstracting} already note that strong abstraction can exclude useful models. In their energy example, a mass intervention maps to the empty high-level intervention but changes the represented energy. They obtain a $\tau$-abstraction by restricting the allowed interventions.\footnote{The same example is numbered 3.16 in \href{https://arxiv.org/pdf/1812.03789v4}{arXiv:1812.03789v4}.} This issue affects an entire class of aggregation mappings. For a surjective affine mapping between real Cartesian state spaces, strong $\tau$-abstraction between acyclic SCMs forces each high-level variable to depend on exactly one low-level variable, with different high-level variables using different low-level variables.

\begin{domainproposition}[Affine abstraction mappings]\label{prop:affine-consistency}
Let $M_L,M_H$ be acyclic SCMs with state spaces $\R^n,\R^m$, and let $\tau(x)=Ax+b$ be surjective. If $M_H$ is a strong $\tau$-abstraction of $M_L$, then
\[
 \tau_j(x)=a_jx_{r_j}+b_j,\qquad a_j\ne0,
\]
where $r_1,\ldots,r_m$ are distinct. \proofref{app:affine-consistency}
\end{domainproposition}

This domain requirement also affects published examples. Examples~1, 3, and~5 of \citet{massidda2024learning} do not satisfy the full-domain consistency condition stated in their Section~2; Appendix~\ref{sec:published-linear-examples} gives the calculations.

Application-oriented work also uses smaller intervention domains. \citet[Remark~32 and Definition~33]{JMLR:v26:23-0058} define constructive abstraction using interventions on complete cells of a given alignment, excluding its ignored cell. This differs from the full canonical domain of \citet{beckers2019abstracting}. We therefore recommend stating the intervention domain explicitly when using constructive abstraction.

The canonical intervention mapping is defined by images of state cylinders. For $\tau(x_1,x_2)=x_1+x_2$ over $\R$, the intervention $X_1\leftarrow a$ has the full high-level state space as its cylinder image because $a+\R=\R$. It therefore maps to the empty high-level intervention. The same holds for binary XOR because $a\oplus\{0,1\}=\{0,1\}$. These interventions can still change the represented outcome of a model. Appendix~\ref{sec:repairs-appendix} uses these mappings to construct counterexamples to the sufficiency claim in Theorem~3 of \citet{massidda2024learning} and the lifting claim in Theorem~5.4 of \citet{beckers2020approximate}, respectively. Restricting the intervention domain recovers the lifting and block-sufficiency conclusions under the assumptions stated below.

\paragraph{Proper intervention domains for retaining all realizable high-level interventions.}
Write $R_K=\bigcup_{j\in K}R_j$ and $B_0=[n]\setminus R_{[m]}$. Define
\begin{equation}
 \boxed{\begin{aligned}
 \Jtau&=\{i\in\Itau:\supp(i)\subseteq B_0\cup R_{\supp(\wt(i))}\},\\
 \Jrel&=\{i\in\Itau:\supp(i)\subseteq R_{\supp(\wt(i))}\}.
 \end{aligned}}\label{eq:targetdomain}
\end{equation}
For block-linear mappings on real Cartesian spaces with disjoint input blocks, $\Jrel$ consists exactly of interventions on unions of complete relevant sets (Lemma~\ref{lem:linear-relevant-domain}). This is the domain used in our clarification of the block-sufficiency result of \citet[Theorem~3]{massidda2024learning}.

These domains are determined by $\tau$, without a given partition or a change to $\wt$. We regard an assignment to a relevant variable as reasonable only if that variable is relevant to a targeted high-level variable. Both domains impose this rule; $\Jrel$ also excludes interventions on $B_0$. This distinction matters when omitted variables affect retained ones.

If $\wt(i)=(K\leftarrow b)$, deleting assignments outside $R_K$ gives $i_0\in\Jrel$ with the same image. The larger low-level cylinder still fixes the targeted values to $b$, and its image contains the original high-level cylinder. Hence
\begin{equation}
 \wt(\Jrel)=\wt(\Jtau)=\wt(\Itau).\label{eq:coverage}
\end{equation}
Every realizable high-level intervention is retained, while assignments outside the stated supports are removed. Neither domain is necessarily closed under composition. Appendix~\ref{app:alignment-domains} compares these domains with the complete-cell rule.

\begin{figure}[!ht]
\centering
\includegraphics[width=.94\linewidth]{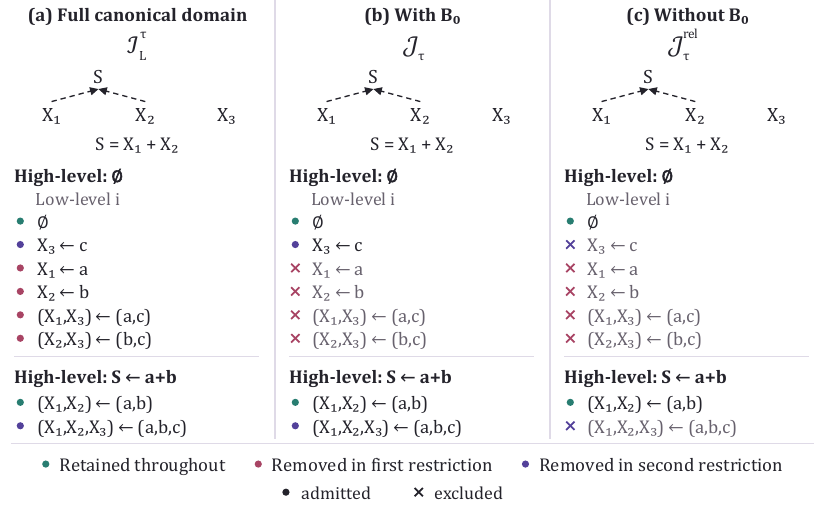}
\caption{\textbf{Restricting low-level interventions while preserving high-level coverage.} For $\tau(x_1,x_2,x_3)=x_1+x_2$ over $\R$, $R_S=\{1,2\}$ and $B_0=\{3\}$. The same eight intervention families are grouped by their image under $\wt$; all parameters are real. Dots mark admitted families and crosses mark excluded families. The domain $\Jtau$ excludes assignments to $X_1$ or $X_2$ that map to the empty high-level intervention; $\Jrel$ additionally excludes the remaining interventions assigning $X_3$. All three domains realize $\varnothing$ and every $S\leftarrow s$, $s\in\R$. Dashed arrows indicate dependence in the abstraction mapping.}
\label{fig:sum}
\end{figure}

\paragraph{Clarifying intervention domains.}
\label{sec:repairs}
On $\Jtau$, we recover the finite-state constructive lifting conclusion of
\citet[Theorem~5.4]{beckers2020approximate}, under their deterministic-context
convention. On $\Jrel$, we recover the block-matrix sufficiency conclusion of
\citet[Theorem~3]{massidda2024learning}.
This does not establish the
unrestricted linear biconditional. Appendix~\ref{sec:repairs-appendix}
states the assumptions and limits, including an equivalence for ordered
blocks and the specified context map.

\subsection{A necessary and sufficient condition for constructivity}\label{sec:domain-equivalence}
Surprisingly, on these restricted intervention domains, our composition condition becomes both necessary and sufficient for constructivity.

\begin{theorem}[Constructivity on the target-relevant domain]\label{thm:equivalence}
On full Cartesian state spaces with finitely many coordinates and $|\cY_j|\ge2$, let $\tau:\cX\twoheadrightarrow\cY$ satisfy $\wt(\Jtau)=\mathcal I_H^*$, where $\mathcal I_H^*$ contains all high-level hard interventions. Then
\begin{equation}
 \boxed{\tau\text{ is constructive}\quad\Longleftrightarrow\quad\operatorname{Comp}_{\Jtau}.}\label{eq:equivalence}
\end{equation}
The same statement holds with $\Jrel$.
\end{theorem}

\begin{figure}[!ht]
\centering
\includegraphics[width=0.85\linewidth]{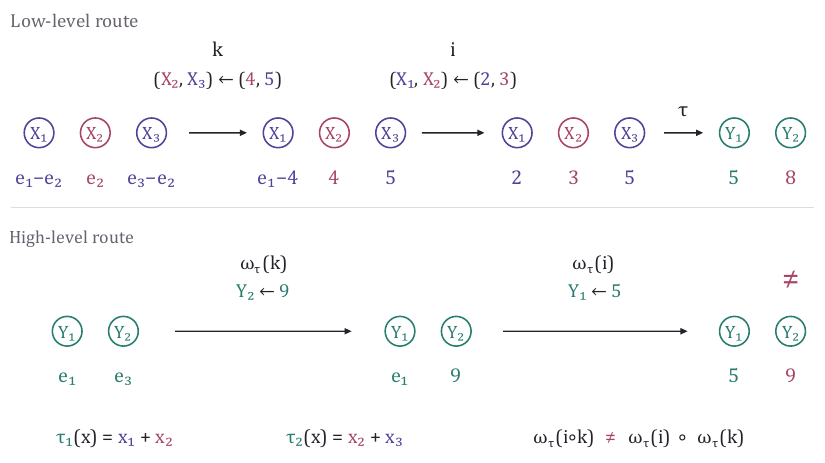}
\caption{\textbf{Composition fails for overlapping sums.} In Example~\ref{ex:overlapping-sums}, applying $k$ and then $i$ gives $(Y_1,Y_2)=(5,8)$ under $\tau$, whereas composing their images under $\omega_\tau$ gives $(5,9)$.}
\label{fig:overlapping-sums}
\end{figure}

\begin{example}[Overlapping sums]\label{ex:overlapping-sums}
\leavevmode\par
\noindent\begin{minipage}[c]{0.27\linewidth}
\centering
\includegraphics[width=\linewidth]{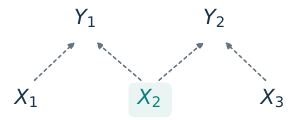}
\end{minipage}\hfill
\begin{minipage}[c]{0.69\linewidth}
Let $\tau:\R^3\to\R^2$ be given by
\[
 \tau_1(x)=x_1+x_2,\qquad \tau_2(x)=x_2+x_3.
\]
The dashed arrows indicate dependence in $\tau$, not causal edges. Both outputs depend on $X_2$.
\end{minipage}

Consider low-level and high-level models with real-valued endogenous variables and structural equations
\[
 X_2=E_2,\quad X_1=E_1-X_2,\quad X_3=E_3-X_2;
 \qquad Y_1=U_1,\quad Y_2=U_2,
\]
with context spaces $\R^3,\R^2$ and $\tau_{\mathcal U}(e)=(e_1,e_3)$. First consider $h=(X_1\leftarrow2)$. Its cylinder image is $\R^2$, so $\wt(h)=\varnothing$, yet its decoded outcome is $(2+e_2,e_3)$ rather than $(e_1,e_3)$. This violates full-domain consistency. The restricted domain excludes $h$ because it assigns a relevant variable without targeting either high-level variable. On $\Jtau=\Jrel$, consistency holds: fixing either sum's input pair leaves the other sum equal to its noise, and assigning all three variables fixes both sums. Every high-level intervention remains covered, so these models form a $\tau$-abstraction on this domain.

Now take the admitted interventions
\[
 \begin{aligned}
 i&=(X_1,X_2)\leftarrow(2,3),&\qquad \wt(i)&=(Y_1\leftarrow5),\\
 k&=(X_2,X_3)\leftarrow(4,5),&\qquad \wt(k)&=(Y_2\leftarrow9).
 \end{aligned}
\]
As Figure~\ref{fig:overlapping-sums} shows, applying $k$ and then $i$ overwrites the shared $X_2$ from $4$ to $3$. Consequently,
\[
 \begin{aligned}
 \wt(i\circ k)&=\wt\bigl((X_1,X_2,X_3)\leftarrow(2,3,5)\bigr)=(Y_1,Y_2)\leftarrow(5,8),\\
 \wt(i)\circ\wt(k)&=(Y_1,Y_2)\leftarrow(5,9).
 \end{aligned}
\]
At the high level, the later assignment to $Y_1$ preserves $Y_2=9$; its low-level implementation changes $Y_2$ to $8$ through $X_2$. Composition preservation forbids this interference. Theorem~\ref{thm:equivalence} shows that, with full high-level intervention coverage, it forces the relevant sets to be disjoint.
\end{example}

\begin{corollary}[Application to causal models]\label{cor:restricted-abstraction}
Suppose $(M_H,\mathcal I_H^*)$ is a $\tau$-abstraction of $(M_L,\Jtau)$. Then its abstraction mapping is constructive if and only if $\operatorname{Comp}_{\Jtau}$ holds. The same statement holds with $\Jrel$.
\end{corollary}
\begin{proof}
The abstraction assumes consistency, a surjective $\tau$, and $\wt(\Jtau)=\mathcal I_H^*$. Apply Theorem~\ref{thm:equivalence}; the argument for $\Jrel$ is the same.
\end{proof}
Appendix~\ref{app:equivalence} proves both domain versions. The corollary requires model consistency on the specified domain; composition characterizes the mapping's constructivity under this assumption and full high-level intervention coverage.

\begingroup
\subsection{From Set Equality to Interventional Consistency}\label{sec:exact-transform}

This section illustrates that our composition condition still implies constructivity when we switch from the framework of \citet{beckers2019abstracting} to that of \citet{rubenstein2017causal}.

Theorem~\ref{thm:equivalence} equates a property of the abstraction mapping $\tau$ with an algebraic property of $\wt$: preservation of intervention composition. Its proof needs a connection between $\tau$ and $\wt$. Definition~\ref{def:canonical} supplies that connection through cylinder equality, which determines $\wt$ from $\tau$. The theorem consequently requires neither a pair of SCMs nor interventional consistency. Under its remaining assumptions, the implication from composition preservation to constructivity can be summarized schematically as
\[
 \text{set equality} + \text{composition preservation}
 \;\Longrightarrow\; \text{constructivity}.
\]

Alternatively, model consistency can also connect mappings $\tau$ and $\omega$. The following version of the sufficient implication uses the distributional consistency of exact transformations \citep{rubenstein2017causal}; it does not assume Definition~\ref{def:canonical} for $\omega$. Instead, $\omega$ can be specified separately, subject to distributional consistency and the other conditions stated below. Under those conditions, the result can be summarized schematically as
\[
 \text{interventional consistency} + \text{composition preservation}
 \;\Longrightarrow\; \text{constructivity}.
\]

\begin{theorem}[Composition in exact transformations]\label{thm:exact-transform}
Use the state spaces of Section~\ref{sec:setting}, with measurable maps and measurable singleton sets. Let $\tau:\cX\twoheadrightarrow\cY$ and $\omega:D\to\mathcal I_H^*$ define an exact transformation between SCMs: $\omega$ is surjective and order-preserving, and
\begin{equation}
 \tau_{\#}P_L^i=P_H^{\omega(i)}\qquad(i\in D),
 \label{eq:exact-distribution}
\end{equation}
where $P_L^i,P_H^h$ are the interventional outcome distributions under fixed exogenous laws, and $\tau_{\#}$ denotes pushforward. Both levels use hard interventions in their given coordinates. Suppose $D$ contains every $(V_L\leftarrow x)$ and admits $(S\leftarrow s')$ for every $s'\in\cX_S$ whenever $(S\leftarrow s)\in D$. If
\begin{equation}
 i\circ k\in D,\qquad \omega(i\circ k)=\omega(i)\circ\omega(k)
 \qquad(i,k\in D),
 \label{eq:exact-composition}
\end{equation}
then $\tau$ is constructive.
\proofref{app:exact-transform}
\end{theorem}

If we replace the distributional consistency condition~\eqref{eq:exact-distribution} with pointwise consistency as in Equation~\eqref{eq:consistency}, with $\omega$ replacing $\wt$, the same result holds by the same proof.

The intuition behind this result is that the set equality used in Theorem~\ref{thm:rigidity} can be viewed, informally, as a weaker or coarser requirement for consistency between the low and high levels than interventional consistency. Consider the sum mapping $\tau(x_1,x_2)=x_1+x_2$ from Section~\ref{sec:domain-restriction}. The natural correspondence $(X_1,X_2)\leftarrow(a,b)$  and $Y\leftarrow a+b$ satisfies set equality. And the problematic correspondence $X_1\leftarrow a$ and $\varnothing$ also satisfies set equality, where $\varnothing$ denotes the high-level empty intervention. However, the former correspondence satisfies interventional consistency but the latter correspondence does not. This illustrates the sense in which set equality is weaker.

And formally, as the proof of Theorem~\ref{thm:exact-transform} shows, interventional consistency, together with composition preservation and the stated coverage and domain conditions, implies this set equality. The proof can then be completed using the same reasoning as in Theorem~\ref{thm:rigidity}.
\endgroup

\section{A controlled learning example}\label{sec:application}
In Section~\ref{sec:domain}, we show that composition preservation exactly characterizes constructivity on the restricted intervention domains (Theorem~\ref{thm:equivalence}). Intuitively, it is a property of model behavior: it gives us a sense of how the low- and high-level models behave when interventions are combined. When we expect the underlying mechanism to be constructive, it is therefore natural to encourage composition preservation through a regularization term in the learning objective.

Composition preservation requires $\wt(i\circ h)=\wt(i)\circ\wt(h)$. The idea behind the loss is to penalize any difference between the high-level states produced by the interventions on the two sides of this equality. We now derive the composition loss term from this equality.

Suppose the first intervention is $h=(V_L\leftarrow x)$ and the next low-level intervention $i$ corresponds to $Y_k\leftarrow c$. Write $i\circ h=(V_L\leftarrow x')$. Composition preservation then requires (Lemma~\ref{lem:closure-from-comp})
\[
 (V_H\leftarrow\tau(x'))=(Y_k\leftarrow c)\circ(V_H\leftarrow\tau(x)).
\]
Both sides give $Y_k\leftarrow c$. For $j\ne k$, the left-hand side gives $Y_j\leftarrow\tau_j(x')$ and the right-hand side gives $Y_j\leftarrow\tau_j(x)$, so composition requires $\tau_j(x')=\tau_j(x)$. {For a learned abstraction mapping $\tau_\theta$ with $m\ge 2$ real-valued outputs, \emph{Output Comp} averages their squared differences over the $m-1$ other outputs and over sampled states and interventions. For each sample $r$, let $x^{(r)}$ be the input state and $i_r$ the low-level intervention corresponding to $Y_{k_r}\leftarrow c_r$. Applying the assignments in $i_r$ to $x^{(r)}$ gives $x'^{(r)}$.
\begin{equation}
 \mathcal L_{\mathrm{Comp}}(\theta)
 =\frac{1}{B(m-1)}\sum_{r=1}^{B}\sum_{\substack{1\le j\le m\\j\ne k_r}}
   \bigl[\tau_{\theta,j}(x'^{(r)})-\tau_{\theta,j}(x^{(r)})\bigr]^2.
 \label{eq:learning-comp-loss}
\end{equation}}

\paragraph{A fully supervised learning example.}
We illustrate how this loss can be used to learn a nonlinear abstraction mapping. Each labeled state contains four pairs of low-level variables $x=((a_j,b_j))_{j=1}^4\in\R^8$ and the values of four high-level variables $Y_1,\ldots,Y_4$. The model predicts
\[
 \tau_{\theta,j}(x)=\log\!\left((1-w_{\theta,j}(x))e^{a_j}
       +w_{\theta,j}(x)e^{b_j}\right).
\]
Each weight $w_{\theta,j}(x)\in(0,1)$ can depend on all eight inputs. The target mapping has the same form, with each weight depending only on its own pair. All methods know the pair assignment. We ask whether Comp helps prediction when pairs that were correlated during training become independent at test time.

Let $x'$ be $x$ with its $k$th pair set to $(c,c)$. The formula above gives $\tau_{\theta,k}(x')=c$ for every $\theta$. For this low-level intervention $i=(a_k,b_k)\leftarrow(c,c)$, the corresponding high-level intervention is $Y_k\leftarrow c$. Computing this loss requires knowing which high-level variable the sampled intervention targets. In this example, the known input pairs and the form of the abstraction mapping determine that target. Both restricted domains allow $i$. Setting several pairs in the same way realizes every high-level hard intervention (Appendix~\ref{app:learning}).

At each training step we form $B=128$ states $x^{(r)}$ by drawing their four pairs independently, with replacement, from the training data, keeping the two entries of each pair together. We draw $k_r$ uniformly from the four pairs and $c_r\sim N(0,1)$, then set pair $k_r$ to $(c_r,c_r)$ to obtain $x'^{(r)}$. {The training objective is
\begin{equation}
 \mathcal L(\theta) = \text{prediction MSE} + \lambda\,\mathcal L_{\mathrm{Comp}}(\theta).
 \label{eq:learning-total-loss}
\end{equation}}
Only the prediction term needs target labels. Validation selects $\lambda=1$ for Output Comp.\par

\begin{figure}[!ht]
\centering
\includegraphics[width=\linewidth]{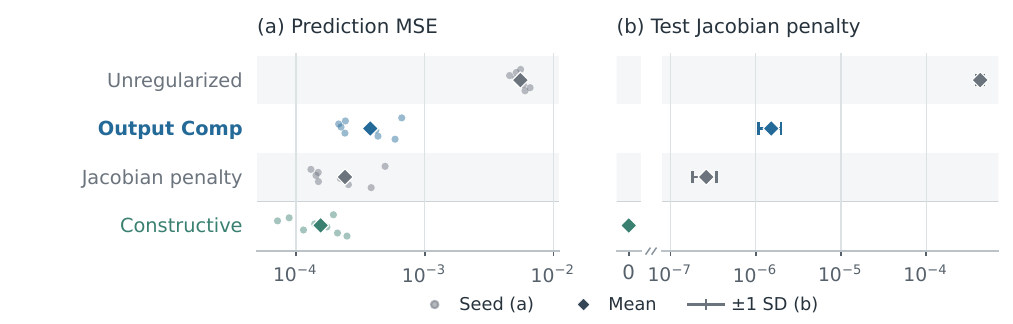}
\caption{\textbf{Learning with Output Comp.} Left, prediction MSE on independent input pairs (one dot per training seed). Right, mean squared partial derivatives of each output with respect to inputs outside its own pair, on one test set shared by all methods and seeds. Diamonds show means across eight seeds. Bars show one sample standard deviation on either side of the mean.}
\label{fig:learning}
\end{figure}

\paragraph{Setting and results.}
Training uses 64 labeled states with correlation $0.95$ between input pairs. Testing removes this correlation while keeping each pair's distribution fixed. Selection uses 1,024 labeled validation states per development seed, and final evaluation uses eight fresh training seeds. The methods in Figure~\ref{fig:learning} each train for 3,000 steps. Appendix~\ref{app:learning} gives the sampling details, tuning procedure, and additional controls.

Output Comp reduces mean prediction MSE from $5.52\times10^{-3}$ for the same unregularized network to $3.78\times10^{-4}$. The Jacobian penalty ($2.41\times10^{-4}$) and the Constructive model ($1.55\times10^{-4}$) give lower prediction errors. Output Comp reduces the test Jacobian penalty from $4.29\times10^{-4}$ to $1.52\times10^{-6}$. In this family, a nonzero partial derivative with respect to an input in another pair means that this input is relevant to both outputs (Appendix~\ref{app:learning-evaluation}).

\section{Related work}\label{sec:related}
\label{sec:related-work}

\paragraph{Constructivity and graphical abstraction.}
\citet{beckers2019abstracting} conjectured that strong abstraction implies constructivity under minor technical conditions. \citet{massidda2024learning} gave linear results under faithfulness and no-cancellation assumptions; Appendix~\ref{sec:repairs-appendix} clarifies the intervention domain of their Theorem~3. Cluster DAGs support causal identification \citep{anand2023causal}. \citet{schooltink2024aligning} relate graphical and functional abstractions under additional conditions, including bijective range maps; our criterion does not remove those conditions.

\paragraph{Composition and non-aligned interventions.}
\citet[Appendix~B and Proposition~70]{lorenz2026causal} study intervention monoids and homomorphisms and establish composition preservation for constructive abstractions on induced domains. We instead characterize constructivity using the canonical intervention mapping on restricted domains that preserve high-level coverage. \citet{englberger2025causal} discuss non-constructive abstractions with non-aligned interventions; our universality result keeps the same low-level coordinate interventions.

\begingroup
\paragraph{Learned representations.}
\citet{NEURIPS2025_dbb98528} prove universality for input-restricted distributed abstractions using layerwise alignment bijections; our construction keeps one fixed edgeless SCM and fixed low-level intervention coordinates. CPMs, RAVEL, and DAS study interventions in learned representations \citep{wu2023causal,huang2024ravel,geiger2024finding}. Our experiment derives training constraints from canonical intervention composition.\par
\endgroup

\section{Discussion and conclusion}
One fixed edgeless model admits strong abstractions with arbitrary high-level graphs, despite strong regularity conditions.
\begingroup
On the stated restricted domains, our characterization has two operational consequences. Under the assumptions of Theorem~\ref{thm:equivalence}, a violation of Comp witnesses non-constructivity. Conversely, constructive mappings preserve finite compositions of allowed interventions; with model consistency on that domain, the corresponding sequences remain consistent across levels. These equalities also motivate the training constraints in Section~\ref{sec:application}.

The Cartesian state-space and intervention-coverage assumptions are natural for disjoint sum or average aggregations with interventions on complete input blocks. They require further justification when the state spaces or feasible interventions are constrained. Appendix~\ref{app:no-cancellation} examines no-cancellation as a complementary route and explains the additional restrictions needed for its nonlinear extension.\par
\endgroup

\paragraph{Limitations.}
The main limitation is practical. Because Comp constrains $\omega_\tau$, using it in our loss requires knowing how some low-level interventions correspond to high-level interventions. And its prediction gains do not establish a unique advantage over explicit constructivity. Finite tests on a continuous domain can find failures but cannot establish constructivity.

\section*{Reproducibility statement}
The appendices give complete proofs, generated-data definitions, learning objectives, selection rules, and training budgets. Saved configurations, source and data hashes, and per-seed results accompany the experiment. The figure and result table can be rebuilt from these records without model training.

\section*{AI use statement}
Generative AI assisted with literature search, mathematical derivations, writing proofs, designing and giving feedback on methodology and experiments, generating synthetic data, and implementing and executing code. It also provided critical ingredients for proving mathematical claims. The authors take full responsibility for the correctness and final content of this work, including any text, claims, derivations, proofs, or code produced with the assistance of generative AI.

\bibliographystyle{iclr2027_conference}
\bibliography{references}
\clearpage
\appendix
\section{Proof of Theorem~\ref{thm:universality}}
\label{app:proof-universality}
\label{app:universality}

\begin{proof}
Fix $m\ge1$. Use the following low-level SCM for every DAG on $[m]$:
\begin{equation}
 M_{L,m}:\qquad Z_{j,s}=E_{j,s},
 \qquad E_{j,s}\stackrel{\mathrm{iid}}{\sim}N(0,1),
 \qquad j\in[m],\ s\in\{0,1\}.
 \label{app:eq-universal-low}
\end{equation}
It has $2m$ real-valued endogenous variables and no edges.

Let $G$ be any DAG on $[m]$. For $p=(p_r)_{r\in\pa_G(j)}$ and
$u=(u_0,u_1)$, define
\begin{align}
 w_j(p)&=\frac{1}{1+\exp(-\sum_{r\in\pa_G(j)}p_r)},
 \label{app:eq-weights}\\
 F_j(p,u)&=\log\bigl((1-w_j(p))e^{u_0}+w_j(p)e^{u_1}\bigr).
 \label{app:eq-mechanism}
\end{align}
An empty parent sum is zero. For all arguments,
\begin{equation}
 0<w_j(p)<1,\qquad
 F_j(p,(a,a))=a,\qquad
 \frac{\partial F_j}{\partial u_0}>0,\quad
 \frac{\partial F_j}{\partial u_1}>0.
 \label{app:eq-mechanism-properties}
\end{equation}
Put $U_j=(E_{j,0},E_{j,1})$ and let $\tau_{\mathcal U}$ group the
$2m$ scalar contexts into these $m$ pairs. This map is a bijection,
and it sends the context law to the product of $m$ bivariate standard
normal laws.

In any topological ordering of $G$, define the high-level SCM and the
abstraction mapping recursively by
\begin{equation}
 M_{H,G}:\ Y_j=F_j(Y_{\pa_G(j)},U_j),
 \qquad
 (\tau_G)_j(z)=F_j((\tau_G)_{\pa_G(j)}(z),z_j),
 \label{app:eq-universal-high}
\end{equation}
where $z_j=(z_{j,0},z_{j,1})$. In this proof, write
$M_{L,m}$, $M_{H,G}$, and $\tau_G$ as $M_L$, $M_H$, and $\tau$.

First, $\tau$ is surjective. Given $y\in\R^m$,
choose $z_{j,0}=z_{j,1}=y_j$ for every $j$. Induction along the
topological ordering and~\eqref{app:eq-mechanism-properties} give
$\tau(z)=y$.
For a high-level intervention $k=(K\leftarrow a)$, use
\begin{equation}
 i=(Z_{j,0},Z_{j,1})_{j\in K}\leftarrow(a_j,a_j)_{j\in K}.
 \label{app:eq-paired-intervention}
\end{equation}
Every state in $\operatorname{Rst}(V_L,i)$ maps into $\operatorname{Rst}(V_H,k)$. Conversely, for every
$y\in \operatorname{Rst}(V_H,k)$ the diagonal preimage just constructed belongs to
$\operatorname{Rst}(V_L,i)$. Therefore $\tau(\operatorname{Rst}(V_L,i))=\operatorname{Rst}(V_H,k)$, so every high-level
intervention is in the image of $\wt$.

We next prove consistency for every canonical intervention. Fix
$i\in\Itau$ and write
$\wt(i)=(K\leftarrow a)$. If $j\in K$, then $i$ must set both
$Z_{j,0}$ and $Z_{j,1}$. Otherwise, varying an unset member of this
pair while holding all other coordinates fixed would preserve all
parent outputs and change $\tau_j$ strictly
by~\eqref{app:eq-mechanism-properties}. This contradicts
$\tau_j=a_j$ on $\operatorname{Rst}(V_L,i)$.

If $j\notin K$, then $i$ must set neither member of the pair. Indeed,
suppose that it sets one member to $c$. Fix parent values $p$ that are
compatible with $y_K=a$. The contribution of the fixed member to the
positive sum in~\eqref{app:eq-mechanism} gives the finite lower bound
\[
 y_j\ge c+\log\alpha,
 \qquad \alpha\in\{1-w_j(p),w_j(p)\}>0.
\]
But the cylinder $\operatorname{Rst}(V_H,K\leftarrow a)$ permits
arbitrarily negative $y_j$ with these same parent values. This is a
contradiction.

For a context $e$, let $y=\tau(M_L^i(e))$. Since
$M_L^i(e)\in \operatorname{Rst}(V_L,i)$, we have $y_j=a_j$ for $j\in K$. For
$j\notin K$, the intervention leaves both low-level equations in the
pair unchanged. Hence
\[
 y_j=a_j\quad(j\in K),
 \qquad y_j=F_j(y_{\pa_G(j)},U_j(e))\quad(j\notin K).
\]
These are exactly the intervened high-level equations. Their unique
solution proves~\eqref{eq:consistency} for all $i\in\Itau$ and all $e$.
Together with surjectivity of $\tau$, $\wt$, and the context map, this
proves strong abstraction on the full canonical domain.

Finally, $w_j$ is strictly increasing in each parent argument, and
$F_j$ varies strictly with $w_j$ whenever $u_0\ne u_1$. Thus every edge
of $G$ occurs in the dependence graph of the high-level structural
functions, and there are no other edges: $G_{M_{H,G}}=G$.
All structural functions and $\tau$ are real analytic. In topological
order, the Jacobian submatrix consisting of the columns for
$Z_{j,0}$, $j\in[m]$, is triangular with strictly positive diagonal.
Thus $\operatorname{rank}J_\tau(z)=m$ for every $z\in\R^{2m}$.
The low-level scalar noises and the high-level noise blocks are
independent and have full support. The high-level observational law
also has full support: the preimage under the continuous surjection
$\tau$ of every nonempty open set is nonempty and open, and therefore
has positive Gaussian probability.

For an edge $r\to j$, set every pair other than those for $r$ and $j$
to diagonal values, and choose $z_{j,0}\ne z_{j,1}$. Varying $z_{r,0}$
changes both $\tau_r$ and $\tau_j$, so their relevant sets overlap.
Thus $\tau$ is non-constructive whenever $G$ contains an edge.
\end{proof}

\section{Composition preservation and full-domain rigidity}
\label{app:proof-rigidity}

We use the setting and definitions of Section~\ref{sec:setting}. On a Cartesian product with finitely many
coordinates, each $\tau_j$ depends only on $R_j$: two states that
agree on $R_j$ can be joined by changing irrelevant coordinates one at a
time, without changing $\tau_j$. Since $|\cY_j|\ge2$, distinct high-level
hard interventions have distinct cylinders, so the canonical image is
unique. In particular,
\[
 \wt(V_L\leftarrow x)=(V_H\leftarrow\tau(x)).
\]

The full-domain composition condition is
\begin{equation}
 i\circ k\in\Itau,\qquad
 \wt(i\circ k)=\wt(i)\circ\wt(k)
 \qquad(i,k\in\Itau).
 \label{app:eq-full-comp}
\end{equation}
Both rigidity proofs use the following lemma.

\begin{samepage}
\begin{lemma}[Relevant coordinates of untargeted outputs]
\label{lem:untargeted-relevance}
Let $\mathcal D\subseteq\Itau$ contain $(V_L\leftarrow x)$ for every
$x\in\cX$. Suppose composition is preserved for each pair
$(i,(V_L\leftarrow x))$ with $i\in\mathcal D$. If $\wt(i)$ does not
set $Y_j$, then
\begin{equation}
 \supp(i)\cap R_j=\varnothing.
 \label{app:eq-no-untargeted-overwrite}
\end{equation}
\end{lemma}
\end{samepage}
\begin{proof}
If $i$ sets $X_r$ and $x,x'$ differ only in coordinate $r$, then
$i\circ(V_L\leftarrow x)=i\circ(V_L\leftarrow x')$. Applying
$\wt$ gives
\[
 \wt(i)\circ(V_H\leftarrow\tau(x))
 =\wt(i)\circ(V_H\leftarrow\tau(x')).
\]
Since $\wt(i)$ does not set $Y_j$, this equality implies
$\tau_j(x)=\tau_j(x')$.
Thus $r\notin R_j$.
\end{proof}

\begin{proof}[Proof of Theorem~\ref{thm:rigidity}]
Apply Lemma~\ref{lem:untargeted-relevance} with $\mathcal D=\Itau$.
Fix $j\in[m]$, $a\in\cX$, and
$h=(R_j\leftarrow a_{R_j})$. Dependence only on $R_j$ gives
\begin{equation}
 \tau(\operatorname{Rst}(V_L,h))\subseteq\{y\in\cY:y_j=\tau_j(a)\}.
 \label{app:eq-relevance-cylinder}
\end{equation}
For the reverse inclusion, take $y$ in the set on the right. By
surjectivity of $\wt$, there is an $i\in\Itau$ with
\[
 \wt(i)=([m]\setminus\{j\}\leftarrow y_{-j}).
\]
Let $a'$ be the state assigned by $i\circ(V_L\leftarrow a)$. By
Lemma~\ref{lem:untargeted-relevance}, $i$ sets no coordinate in $R_j$.
Thus $a'\in \operatorname{Rst}(V_L,h)$. Composition preservation gives
\begin{align*}
 (V_H\leftarrow\tau(a'))
 &=\wt(i\circ(V_L\leftarrow a))\\
 &=\wt(i)\circ(V_H\leftarrow\tau(a))=(V_H\leftarrow y).
\end{align*}
Hence $\tau(a')=y$, which proves equality
in~\eqref{app:eq-relevance-cylinder}. Thus $h$ is canonical and
$\wt(h)=(j\leftarrow\tau_j(a))$. For $k\ne j$, applying
Lemma~\ref{lem:untargeted-relevance} to $h$ gives
$R_j\cap R_k=\varnothing$. This proves constructivity.
\end{proof}

\section{Properties of the target-relevant domains}
\label{app:domain-properties}

\begin{samepage}
\begin{lemma}[Coverage and interventions on all variables]
\label{lem:target-coverage}
For every surjective abstraction mapping $\tau$, both $\Jtau$ and
$\Jrel$ contain
$\varnothing$, and
\begin{equation}
 \wt(\Jrel)=\wt(\Jtau)=\wt(\Itau).
 \label{app:eq-target-coverage}
\end{equation}
Moreover, for every $x\in\cX$,
\[
 (V_L\leftarrow x)\in\Jtau,
 \qquad q_x=(R_{[m]}\leftarrow x_{R_{[m]}})\in\Jrel,
\]
and
\[
 \wt(V_L\leftarrow x)=\wt(q_x)=(V_H\leftarrow\tau(x)).
\]
If $B_0\ne\varnothing$, then $(V_L\leftarrow x)\notin\Jrel$.
\end{lemma}
\end{samepage}
\begin{proof}
The empty intervention satisfies both filters. Both
$(V_L\leftarrow x)$ and $q_x$ have cylinder image $\{\tau(x)\}$
because $\tau$ does not depend on $B_0$. Their images under $\wt$
have support $[m]$. Their low-level supports are $[n]$ and $R_{[m]}$,
respectively. These supports satisfy the claimed domain conditions.

For coverage, fix $i=(S\leftarrow s)\in\Itau$ with
$\wt(i)=(K\leftarrow b)$. Keep only the assignments to coordinates
relevant to the outputs in $K$:
\[
 i_K=(S\cap R_K\leftarrow s_{S\cap R_K}).
\]
The inclusion $\operatorname{Rst}(V_L,i)\subseteq \operatorname{Rst}(V_L,i_K)$ gives
$\operatorname{Rst}(V_H,K\leftarrow b)\subseteq\tau(\operatorname{Rst}(V_L,i_K))$.
Conversely, given $x\in \operatorname{Rst}(V_L,i_K)$, make the assignments in
$S\setminus R_K$ to obtain $x'\in \operatorname{Rst}(V_L,i)$. These changes affect none
of the coordinates $\tau_j$ for $j\in K$, so $\tau_K(x)=b$.
Thus $\tau(\operatorname{Rst}(V_L,i_K))=\operatorname{Rst}(V_H,K\leftarrow b)$ and $i_K\in\Jrel$.
The inclusions $\Jrel\subseteq\Jtau\subseteq\Itau$ prove the claim.
\end{proof}

\begin{samepage}
\begin{lemma}[Removing assignments to $B_0$]
\label{lem:ignored-projection}
Let $p(i)$ delete all assignments of $i$ to $B_0$. Then
\[
 \tau(\operatorname{Rst}(V_L,i))=\tau(\operatorname{Rst}(V_L,p(i))),
 \qquad p(i\circ k)=p(i)\circ p(k).
\]
Consequently $i\in\Jtau$ if and only if $p(i)\in\Jrel$, and
$\wt(i)=\wt(p(i))$ whenever $i$ is canonical. Closure under composition
on one of the two domains is equivalent to closure on the other, and
composition preservation on all pairs in one domain is equivalent to
that on all pairs in the other.
\end{lemma}
\end{samepage}
\begin{proof}
Assignments to $B_0$ do not affect the image under $\tau$, and removing
these assignments commutes with intervention composition. These facts prove both
displayed identities and the membership equivalence. Every intervention
in $\Jrel$ is also an intervention in $\Jtau$ and may be extended by
arbitrary assignments to $B_0$. Applying the same identities to each
composite proves the final claims.
\end{proof}

This lemma concerns the abstraction mapping and its canonical
intervention domain. The SCM consistency requirements on the two
domains can still differ: a coordinate outside $R_{[m]}$ may affect
coordinates in $R_{[m]}$ through the low-level equations.
Theorem~\ref{thm:equivalence} applies to both domains.

\subsection{The support filter alone does not ensure closure}
\label{app:domain-closure}

For binary coordinates, let $\tau(a,z_0,z_1)=(a,z_a)$. Then
$R_X=\{A\}$, $R_Y=\{A,Z_0,Z_1\}$, and $B_0=\varnothing$.
The interventions
\[
 i=(A\leftarrow1),\qquad k=(A,Z_0)\leftarrow(0,0)
\]
have canonical images $X\leftarrow1$ and $(X,Y)\leftarrow(0,0)$,
so both belong to $\Jtau=\Jrel$. However,
\[
 i\circ k=(A,Z_0)\leftarrow(1,0),\qquad
 \wt(i\circ k)=(X\leftarrow1).
\]
Its support $\{A,Z_0\}$ is not contained in $R_X=\{A\}$, so the
composite belongs to neither restricted domain.

\begin{samepage}
\begin{lemma}[Composition preservation forces closure]
\label{lem:closure-from-comp}
For a surjective abstraction mapping $\tau$ and
$\mathcal D\in\{\Jtau,\Jrel\}$, the following statements are equivalent:
\begin{enumerate}
\item $\wt(i\circ k)=\wt(i)\circ\wt(k)$ whenever
      $i,k,i\circ k\in\mathcal D$.
\item For every $i\in\mathcal D$ and $x\in\cX$,
      \[
       \wt(i\circ(V_L\leftarrow x))
       =\wt(i)\circ(V_H\leftarrow\tau(x)).
      \]
\item $\mathcal D$ is closed under composition and
      $\wt(i\circ k)=\wt(i)\circ\wt(k)$ for all $i,k\in\mathcal D$.
\end{enumerate}
If $\tau$ is constructive, all three statements hold on both domains.
\end{lemma}
\end{samepage}
\begin{proof}
Statement 3 implies statement 1. To prove that 1 implies 2, fix
$i\in\mathcal D$ and $x\in\cX$. Use $k=(V_L\leftarrow x)$ when
$\mathcal D=\Jtau$, and $k=q_x$ from
Lemma~\ref{lem:target-coverage} when $\mathcal D=\Jrel$.
Let $x'$ be the state assigned by $i\circ(V_L\leftarrow x)$.
If $\mathcal D=\Jtau$, both $k$ and $i\circ k$ assign all low-level
endogenous variables. If $\mathcal D=\Jrel$, both assign exactly the
coordinates in $R_{[m]}$. Their cylinder images are the singletons
$\{\tau(x)\}$ and $\{\tau(x')\}$, since $\tau$ does not depend on
$B_0$. Their images under $\wt$ set all high-level variables, so
both interventions belong to $\mathcal D$. Statement 1 gives
\[
 \wt(i\circ(V_L\leftarrow x))
 =\wt(i\circ k)
 =\wt(i)\circ(V_H\leftarrow\tau(x)),
\]
which is statement 2.

Assume statement 2 and take $i,k\in\mathcal D$. Intervention composition gives
\[
 \operatorname{Rst}(V_L,i\circ k)
 =\{x'\in\cX:\exists x\in\operatorname{Rst}(V_L,k),\quad
      i\circ(V_L\leftarrow x)=(V_L\leftarrow x')\}.
\]
This identity, statement 2, and canonicality of $k$ give
\begin{align*}
 \tau(\operatorname{Rst}(V_L,i\circ k))
 &=\{y'\in\cY:\exists x\in \operatorname{Rst}(V_L,k),\quad
       \wt(i)\circ(V_H\leftarrow\tau(x))=(V_H\leftarrow y')\}\\
 &=\{y'\in\cY:\exists y\in \operatorname{Rst}(V_H,\wt(k)),\quad
       \wt(i)\circ(V_H\leftarrow y)=(V_H\leftarrow y')\}\\
 &=\operatorname{Rst}(V_H,\wt(i)\circ\wt(k)).
\end{align*}
Thus $i\circ k$ is canonical and has the required image under $\wt$.
Let $S,T$ be the supports of $i,k$, and $K,Q$ the supports of
$\wt(i),\wt(k)$. The support of $i\circ k$ is $S\cup T$, and that
of $\wt(i\circ k)$ is $K\cup Q$. For $\mathcal D=\Jtau$,
\[
 S\cup T\subseteq B_0\cup R_K\cup R_Q=B_0\cup R_{K\cup Q};
\]
the same inclusion without $B_0$ applies for $\mathcal D=\Jrel$.
Hence $i\circ k\in\mathcal D$, proving statement 3.

Finally, suppose $\tau$ is constructive and
$\wt(i)=(K\leftarrow b)$. For $x\in\cX$, let $x'$ be the state
assigned by $i\circ(V_L\leftarrow x)$. For $j\in K$, we have
$x'\in \operatorname{Rst}(V_L,i)$, so $\tau_j(x')=b_j$. For $j\notin K$, the disjoint
relevance sets and the support filter give
$\supp(i)\cap R_j=\varnothing$. Thus $\tau_j(x')=\tau_j(x)$.
These coordinate equalities prove statement 2 on both domains.
\end{proof}

\subsection{Comparison with interventions on complete alignment cells}
\label{app:alignment-domains}

\citet[Definition~31, Remark~32, and Definition~33]{JMLR:v26:23-0058}
start from an alignment: disjoint cells $\Pi_j$ for the high-level
variables, an optional ignored cell, and partial surjective cell maps.
Their intervention mapping is defined for interventions that assign
complete cells, with cell values in the domains of the corresponding
maps, and do not assign the ignored cell. This is a different
domain from the full canonical domain in
\citet[Definition~3.14]{beckers2019abstracting}.

For a direct comparison with our setting, assume the cell maps are
total and the state spaces are full products. Then $R_j\subseteq\Pi_j$.
An intervention on complete cells indexed by $K$ is canonical: it fixes
the outputs in $K$, while all other outputs remain unrestricted. Its
support is contained in $B_0\cup R_K$, so it belongs to $\Jtau$.
It need not belong to $\Jrel$, since a cell may contain coordinates
on which its map does not depend. For example, $\Pi_1=\{X_1,X_2\}$
and $\tau_1(x)=x_1$ give $X_2\in B_0$, although a complete-cell
intervention assigns both coordinates.

If $\Pi_j=R_j$ for every $j$, the complete-cell rule assigns exactly
$R_K$ and is contained in $\Jrel$. The inclusion can be strict.
For $\tau(x_1,x_2)=x_1\lor x_2$ on $\{0,1\}^2$,
\[
 R_Y=\{X_1,X_2\},\qquad
 \wt(X_1\leftarrow1)=(Y\leftarrow1).
\]
This intervention belongs to $\Jrel$ but does not assign the complete
cell. These comparisons concern the domains; consistency of the models
must be checked on the chosen domain.

\section{Proof of Theorem~\ref{thm:equivalence}}
\label{app:proof-equivalence}
\label{app:equivalence}

The target-domain condition is
\begin{equation}
 i\circ k\in\Jtau,\qquad
 \wt(i\circ k)=\wt(i)\circ\wt(k)
 \qquad(i,k\in\Jtau).
 \label{app:eq-target-comp}
\end{equation}

\begin{proof}[Proof of Theorem~\ref{thm:equivalence}]
We use the surjective abstraction mapping $\tau$, the full coverage
$\wt(\Jtau)=\mathcal I_H^*$, and the state spaces from
Section~\ref{sec:setting}.
Suppose first that~\eqref{app:eq-target-comp} holds.
Lemma~\ref{lem:target-coverage} ensures that $\Jtau$ contains all
interventions $(V_L\leftarrow x)$, so
Lemma~\ref{lem:untargeted-relevance} applies with
$\mathcal D=\Jtau$. Fix $j$, $a\in\cX$, and
$h=(R_j\leftarrow a_{R_j})$. Since $\tau_j$ depends only on $R_j$,
the cylinder image of $h$ is contained in
$\{y\in\cY:y_j=\tau_j(a)\}$. For any $y$ in this set, full
high-level intervention coverage gives $i\in\Jtau$ with
\[
 \wt(i)=([m]\setminus\{j\}\leftarrow y_{-j}).
\]
Let $a'$ be the state assigned by $i\circ(V_L\leftarrow a)$.
Lemma~\ref{lem:untargeted-relevance} says that $i$ sets no coordinate
in $R_j$, so $a'\in \operatorname{Rst}(V_L,h)$. Moreover,
\begin{align*}
 (V_H\leftarrow\tau(a'))
 &=\wt(i\circ(V_L\leftarrow a))\\
 &=\wt(i)\circ(V_H\leftarrow\tau(a))=(V_H\leftarrow y).
\end{align*}
Thus $\tau(a')=y$, and
$\tau(\operatorname{Rst}(V_L,h))=\operatorname{Rst}(V_H,j\leftarrow\tau_j(a))$.
Hence $h$ is canonical and belongs to $\Jtau$: its support is $R_j$,
and the support of $\wt(h)$ is $\{j\}$.
Applying Lemma~\ref{lem:untargeted-relevance} to $h$ shows
$R_j\cap R_k=\varnothing$ for all $k\ne j$. Thus $\tau$ is constructive.

Conversely, if $\tau$ is constructive, the final assertion of
Lemma~\ref{lem:closure-from-comp} proves closure and composition
preservation on $\Jtau$. This proves the equivalence.

For $\Jrel$, Lemma~\ref{lem:target-coverage} gives
$\wt(\Jrel)=\wt(\Jtau)$. Thus full high-level intervention coverage
on one domain is equivalent to full coverage on the other.
Lemma~\ref{lem:ignored-projection} also makes their closure and
composition conditions equivalent. The same characterization
therefore holds on $\Jrel$.
\end{proof}

\begingroup
\subsection{Exact transformations with a separately specified intervention mapping}
\label{app:exact-transform}
\begin{proof}[Proof of Theorem~\ref{thm:exact-transform}]
For every $x\in\cX$ and $i\in D$,
\[
 (V_L\leftarrow x)\circ i=(V_L\leftarrow x).
\]
Composition preservation and $\omega(D)=\mathcal I_H^*$ therefore imply
\[
 \omega(V_L\leftarrow x)\circ h=\omega(V_L\leftarrow x)
 \qquad(h\in\mathcal I_H^*).
\]
Consequently $\omega(V_L\leftarrow x)$ must assign every high-level variable: if it leaves $Y_k$ unassigned, composing on the right with $Y_k\leftarrow b$ retains that additional assignment, contradicting the equality. Write $\omega(V_L\leftarrow x)=(V_H\leftarrow y)$. Both models now have fixed outcomes, irrespective of their contexts. Equation~\eqref{eq:exact-distribution} gives
\[
 \delta_{\tau(x)}=\tau_{\#}\delta_x=\delta_y,
\]
so measurable singleton sets give $y=\tau(x)$. Hence
\begin{equation}
 \omega(V_L\leftarrow x)=(V_H\leftarrow\tau(x)).
 \label{app:eq-exact-total}
\end{equation}
This is the only use of distributional consistency in the proof. Pointwise consistency under the same interventions gives the same equality directly, without requiring probability laws.

For $i\in D$ and $x\in\cX$, let $x'$ be the state assigned by
\[
 i\circ(V_L\leftarrow x)=(V_L\leftarrow x').
\]
Applying composition preservation and Equation~\eqref{app:eq-exact-total} yields
\begin{equation}
 \omega(i)\circ(V_H\leftarrow\tau(x))=(V_H\leftarrow\tau(x')).
 \label{app:eq-exact-state}
\end{equation}
As $x$ varies over $\cX$, the resulting $x'$ vary over exactly $\operatorname{Rst}(V_L,i)$. Since $\tau$ is surjective, $\tau(x)$ varies over all of $\cY$, and composing its full assignment with $\omega(i)$ produces exactly the states in $\operatorname{Rst}(V_H,\omega(i))$. Thus
\begin{equation}
 \tau(\operatorname{Rst}(V_L,i))=\operatorname{Rst}(V_H,\omega(i))
 \qquad(i\in D).
 \label{app:eq-exact-canonical}
\end{equation}
By Definition~\ref{def:canonical}, $D\subseteq\Itau$ and $\omega=\wt|_D$. No assumption about other assignments on an admitted support has been used so far.

Next, if $\omega(i)$ leaves $Y_k$ unassigned, then
\begin{equation}
 \supp(i)\cap R_k=\varnothing.
 \label{app:eq-exact-relevance}
\end{equation}
Indeed, for $r\in\supp(i)$ and any $x,x'$ differing only in coordinate $r$,
\[
 i\circ(V_L\leftarrow x)=i\circ(V_L\leftarrow x').
\]
Applying $\omega$ and Equation~\eqref{app:eq-exact-total} gives
\[
 \omega(i)\circ(V_H\leftarrow\tau(x))
 =\omega(i)\circ(V_H\leftarrow\tau(x')).
\]
Since $\omega(i)$ does not assign $Y_k$, this entails $\tau_k(x)=\tau_k(x')$. Thus $r\notin R_k$, proving Equation~\eqref{app:eq-exact-relevance}.

Fix $j$. Full high-level intervention coverage supplies
\[
 i_j=(S_j\leftarrow s_j)\in D,
 \qquad \omega(i_j)=(Y_j\leftarrow b_j).
\]
Equation~\eqref{app:eq-exact-relevance} gives $S_j\cap R_k=\varnothing$ for $k\ne j$. Also $S_j\cap R_j\ne\varnothing$: otherwise assignments to $S_j$ could not change $\tau_j$, whereas Equation~\eqref{app:eq-exact-state} would make it constantly $b_j$. This contradicts surjectivity and $|\cY_j|\ge2$.

For each $s\in\cX_{S_j}$, the domain assumption admits $(S_j\leftarrow s)$. Because its support intersects $R_j$, Equation~\eqref{app:eq-exact-relevance} forces $\omega(S_j\leftarrow s)$ to assign $Y_j$. Equation~\eqref{app:eq-exact-canonical} then makes $\tau_j$ constant on $\operatorname{Rst}(V_L,S_j\leftarrow s)$. This holds for every $s$, so $\tau_j$ depends only on $S_j$ and $R_j\subseteq S_j$. Combining this inclusion with $S_j\cap R_k=\varnothing$ proves $R_j\cap R_k=\varnothing$ for all $k\ne j$.
\end{proof}

The converse from cylinder equality to model consistency fails even when composition is preserved. For example, take binary variables, one context at each level, $M_L:X=0$, $M_H:Y=1$, $\tau(x)=x$, and the identity intervention mapping on all hard interventions (identifying $X$ with $Y$). Cylinder equality and composition preservation hold, but the empty intervention gives $\tau_{\#}P_L^{\varnothing}=\delta_0\ne\delta_1=P_H^{\varnothing}$. Pointwise consistency also fails. Thus cylinder compatibility alone cannot determine whether a given pair of models is consistent.
\endgroup

\section{Proof of Proposition~\ref{prop:affine-consistency}}
\label{app:affine-consistency}

\begin{proof}[Proof of Proposition~\ref{prop:affine-consistency}]
Write $A_{:r}$ for column $r$ of $A$. A low-level cylinder that assigns
coordinates in $S$ has affine image with direction space
$\operatorname{span}\{A_{:r}:r\notin S\}$.
For each $k$, coverage of the high-level intervention that fixes every
variable except $Y_k$ therefore gives a low-level cylinder whose free
columns span $\operatorname{span}(e_k)$. In particular, $A$ has a
nonzero column parallel to each coordinate vector $e_k$.

Suppose row $j$ has at least two nonzero entries. Fix a context $u$
and choose $r$ last among these entries in a low-level causal order.
Deleting column $r$ preserves a nonzero column parallel to $e_k$ for
every $k\ne j$, since $A_{jr}\ne0$. It also preserves another
column with a nonzero $j$th entry. Thus
\[
 \rank A_{:,-r}=m,\qquad
 \tau(\{x:x_r=a\})=\R^m,\qquad
 \wt(X_r\leftarrow a)=\varnothing
 \quad(a\in\R).
\]
All other coordinates on which $\tau_j$ depends precede $X_r$ and
are unchanged by this intervention. For some value $c(u)$ independent
of $a$, consistency would require
\[
 A_{jr}a+c(u)
 =\tau_j(M_L^{X_r\leftarrow a}(u))
 =M_{H,j}^{\varnothing}(\tau_{\mathcal U}(u))
 \quad\text{for every }a\in\R.
\]
This is impossible because $A_{jr}\ne0$. Every row therefore has at
most one nonzero entry. The full row rank of $A$ implies that every
row has exactly one, and that their columns are distinct.
\end{proof}

The argument uses acyclicity and model consistency, rather than
intervention composition, and allows nonlinear structural equations.

\paragraph{Constructivity need not preserve full-domain composition.}
For example, the abstraction mapping $\tau(x_1,x_2)=x_1+x_2$ on
$\R^2$ is constructive and affine, and $\wt$ is surjective. Yet
$\wt(X_1\leftarrow1)=\varnothing$, whereas
\[
 \begin{aligned}
 \wt((X_1\leftarrow1)\circ(V_L\leftarrow(0,0)))&=(S\leftarrow1),\\
 \wt(X_1\leftarrow1)\circ\wt(V_L\leftarrow(0,0))&=(S\leftarrow0).
 \end{aligned}
\]
The full-domain condition therefore fails. The target-domain condition
holds by Theorem~\ref{thm:equivalence}.

\section{Counterexamples and intervention domains}
\label{sec:repairs-appendix}

The two counterexamples below use the same fact about value ranges.
For real addition and binary XOR, fixing one input leaves the full output
range available through the other input:
\[
 a+\mathbb R=\mathbb R,\qquad
 a\oplus\{0,1\}=\{0,1\}.
\]
In the first identity $a\in\mathbb R$; in the second $a\in\{0,1\}$.
Thus the image under $\tau$ of the state cylinder for a single-variable
intervention is the whole high-level state space. By the definition of
$\omega_\tau$, that intervention maps to the empty intervention.
This is a statement about \emph{state cylinders}, not about the actual
solutions of the intervened SCM. The represented solution can still change.

The conclusions being tested are different. The linear theorem claims
that its matrix conditions imply exact abstraction for the given models.
The approximate-abstraction theorem claims that changing the low-level
equations can produce an exact abstraction. The binary example rules out
\emph{every} such recursive low-level model.

We use the definitions in Section~\ref{sec:setting} and the domains in
Equation~\ref{eq:targetdomain}. Here $\gamma$ denotes the context map in
Equation~\ref{eq:consistency}.

\subsection{Constructive lifting: Beckers--Eberhardt--Halpern}
\label{sec:beh-repair}

\paragraph{The published claim.}
Theorem~5.4 of \citet[p.~614]{beckers2020approximate}, numbered Theorem~5.6
in the \href{https://proceedings.mlr.press/v115/beckers20a/beckers20a-supp.pdf}{supplement}
(p.~10), includes the conclusion
\begin{quote}
``then we can find a model $(M'_L,\mathcal I_L)$ that is similar to
$(M_L,\mathcal I_L)$''.
\end{quote}
For completeness, the full mathematical claim is restated below in
our model notation. The prose is restated, rather than quoted.
For finite signatures and recursive deterministic models, its premises are:
\begin{enumerate}
\item $\tau:\mathcal R_L(V_L)\to\mathcal R_H(V_H)$ is constructive;
\item $(M_L,\mathcal I_L)$ and $(M_H,\mathcal I_H)$ are
$\tau$-consistent in the sense of its Definition~2.4;
\item $(M_H,\mathcal I_H)$ is a $\tau$-$\alpha$-approximate
abstraction of $(M_L,\mathcal I_L)$ in the sense of its Definition~3.2.
\end{enumerate}
Its conclusion is that one can find a similar model $(M'_L,\mathcal I_L)$
for which $(M_H,\mathcal I_H)$ is an exact $\tau$-abstraction,
in time polynomial in
$|\mathcal I_L|\,|\mathcal R'_L(U_L)|$.
Here \emph{similar} means that only the equations may change:
the signature and allowed interventions stay fixed.
The source's $\tau$-consistency is a condition on signatures, intervention
sets, and context cardinalities. It is not exact interventional consistency.

\paragraph{The binary XOR example.}
Let the low-level signature have endogenous variables $X_1,X_2$ with
range $\{0,1\}$ and one exogenous variable $E$ with range $\{0\}$.
Let the high-level signature have endogenous variable $S$ with range
$\{0,1\}$ and one exogenous variable $U$ with range $\{0\}$.
Set
\[
 M_L:\quad X_1=0,\quad X_2=0;
 \qquad M_H:\quad S=0;
 \qquad \tau(x_1,x_2)=x_1\oplus x_2.
\]
Allow all nine low-level hard interventions and all three high-level
hard interventions. We now check each premise.

\begin{enumerate}
\item \textbf{Finite signatures and recursive models.}
Each signature is finite. Each model has one context, constant equations,
and an edgeless graph. Both models are therefore recursive deterministic SCMs.

\item \textbf{Constructive abstraction mapping.}
The mapping is surjective because $\tau(0,s)=s$ for $s\in\{0,1\}$.
The partition has one represented block $\{X_1,X_2\}$ and an empty
ignored block. This satisfies the source's Definition~2.6.

\item \textbf{$\tau$-consistency.}
The full list of intervention types and their images is
\[
\begin{array}{c|c|c}
 i & \tau(\operatorname{Rst}(V_L,i)) & \omega_\tau(i)\\ \hline
 \varnothing & \{0,1\} & \varnothing\\
 X_1\leftarrow a & a\oplus\{0,1\}=\{0,1\} & \varnothing\\
 X_2\leftarrow b & \{0,1\}\oplus b=\{0,1\} & \varnothing\\
 (X_1,X_2)\leftarrow(a,b) & \{a\oplus b\} & S\leftarrow a\oplus b
\end{array}
\]
where $a,b\in\{0,1\}$. Thus all $1+2+2+4=9$ low-level
interventions belong to $\Itau$, and
$\omega_\tau(\mathcal I_L)=\{\varnothing,S\leftarrow0,S\leftarrow1\}
=\mathcal I_H$.
The context cardinalities are both one, so
$|\mathcal R_L(U_L)|\ge |\mathcal R_H(U_H)|$ also holds.
These are all three requirements of Definition~2.4.

\item \textbf{$\tau$-$1$-approximate abstraction.}
Use discrete metrics at both levels; in particular,
$d_S(s,s')=\mathbf 1\{s\ne s'\}$ at the high level.
The only context map is $\gamma(0)=0$, and it is surjective.
The errors for the four intervention types above are, respectively,
\[
 0,\qquad a,\qquad b,\qquad 0.
\]
For example, $X_1\leftarrow1$ gives the low-level solution $(1,0)$,
whose XOR is one, while the high-level solution under the empty
intervention is zero. Hence the maximum error is exactly one.
There is only one context map over which to minimize, so the distance
in Definition~3.2 is $d_\tau(M_L,M_H)=1\le\alpha$ for
$\alpha=1$. The theorem imposes no further bound on $\alpha$.
\end{enumerate}

\paragraph{Why the conclusion fails for every similar recursive model.}
Suppose a similar recursive $M'_L$ makes $M_H$ an exact
$\tau$-abstraction. Since $\omega_\tau(X_k\leftarrow a)=\varnothing$,
\[
 \tau\bigl((M'_L)^{X_k\leftarrow a}(0)\bigr)
 =M_H^{\varnothing}(0)=0
 \qquad(k\in\{1,2\},\ a\in\{0,1\}).
\]
Each intervention fixes one coordinate, and XOR zero forces the other
coordinate to match:
\[
\begin{aligned}
 (M'_L)^{X_1\leftarrow0}(0)&=(0,0),&
 (M'_L)^{X_1\leftarrow1}(0)&=(1,1)
 &\quad\Longrightarrow\quad X_1\to X_2,\\
 (M'_L)^{X_2\leftarrow0}(0)&=(0,0),&
 (M'_L)^{X_2\leftarrow1}(0)&=(1,1)
 &\quad\Longrightarrow\quad X_2\to X_1.
\end{aligned}
\]
There are only two endogenous variables, and each intervention leaves the
other equation unchanged. Thus both edges are forced, contradicting acyclicity.

\paragraph{What changes on the restricted domains.}
Here $B_0=\varnothing$ and $R_S=\{X_1,X_2\}$, so
\[
 \Jtau=\Jrel
 =\{\varnothing\}\cup
 \{(X_1,X_2)\leftarrow(a,b):a,b\in\{0,1\}\}.
\]
The four single-variable interventions are excluded. All macro-interventions
are still represented, and the original constant model is exact on every
remaining intervention. The next theorem gives the general repair.

\begin{theorem}[Constructive lifting on $\Jtau$]
\label{thm:beh-domain-repair}
Let the abstraction mapping $\tau:\mathcal X\twoheadrightarrow\mathcal Y$
be constructive on finite Cartesian state spaces. Let $M_H$ be a recursive
deterministic SCM, and let $\gamma:\mathcal E\twoheadrightarrow
\mathcal U$ be any fixed surjection of contexts. There exists a
recursive low-level SCM $M'_L$ on the given micro-signature
such that $M_H$ is its exact abstraction on the entire $\Jtau$,
with context map $\gamma$ and intervention mapping $\omega_\tau$.
If the high-level order is independent of context, the low-level order
can also be chosen independent of context.
With explicit finite tables, the construction takes polynomial time
in the table size and $n|\mathcal E||\mathcal X|$.
\end{theorem}

\begin{proof}
Constructivity gives disjoint, nonempty minimal blocks $R_j$ and
surjections $\bar\tau_j:\mathcal X_{R_j}\twoheadrightarrow
\mathcal Y_j$. Choose a right inverse $r_j$ of each $\bar\tau_j$,
and constants for the ignored coordinates $B_0$.
Write the macro-equation as $Y_j=h_j(Y_{\mathrm{pa}(j)},u)$.
For each coordinate $a\in R_j$ define
\[
 X_a=\left[r_j\!\left(h_j\bigl(
 (\bar\tau_k(X_{R_k}))_{k\in\mathrm{pa}(j)},\gamma(e)
 \bigr)\right)\right]_a.
\]
Give every coordinate in $B_0$ its chosen constant equation.
No coordinate depends on another coordinate in the same represented block.
Order the blocks by a topological order of $M_H$, and put ignored coordinates
first. This gives a recursive model, context by context if necessary.

Fix $i\in\Jtau$, put $\omega_\tau(i)=(K\leftarrow b)$, and let
$x=(M'_L)^i(e)$. For $j\in K$, the canonical cylinder identity
gives $\bar\tau_j(x_{R_j})=b_j$ for every value of the unassigned
coordinates in that block. For $j\notin K$, the definition of $\Jtau$
and disjointness imply that $i$ assigns no coordinate of $R_j$.
All equations in that block therefore remain unchanged, giving
\[
 \bar\tau_j(x_{R_j})
 =h_j\bigl((\bar\tau_k(x_{R_k}))_{k\in\mathrm{pa}(j)},\gamma(e)\bigr).
\]
Thus $\tau(x)$ solves the intervened high-level equations.
Their unique solution proves consistency with the same $\gamma$ for
every intervention. Assigning all relevant coordinates of selected blocks
gives every macro-intervention, proving coverage.
Right inverses can be found by enumerating the finite micro-state table;
the displayed equations then give the stated polynomial construction.
\end{proof}

Replacing the published theorem's allowed low-level domain by $\Jtau$
therefore makes its existence conclusion hold. Existence does not require
the approximate-consistency premise. The context map that satisfies that
premise can be kept unchanged.
Since all total micro-assignments belong to $\Jtau$, the explicit
state table has at most $|\Jtau|$ entries. Thus the tabular construction
is also polynomial in the size of the full restricted intervention family
and the context space. This does not give a polynomial bound for succinct
input encodings with exponentially large state tables.

The proof satisfies each hard assignment even when an intervention
assigns only part of a targeted block. The published construction uses a
fixed right inverse to choose a representative of each macro-value.
That representative need not satisfy the given micro-assignment.
Choosing another representative cannot fix the XOR counterexample on
$\Itau$. Our theorem keeps the source's general deterministic-context
convention. It does not claim that the same lift exists for an arbitrary
prescribed micro-signature with a separate independent exogenous input
for each micro-equation.

\subsection{Linear block sufficiency: Massidda--Magliacane--Bacciu}
\label{sec:massidda-repair}

\paragraph{The published claim.}
Theorem~3 of \citet[p.~2492]{massidda2024learning} is titled
``Block Abstraction''. It states when $M_H$ is a linear $\mathbf T$-abstraction of $M_L$.
The following restatement uses our model symbols and retains the source's
quantifiers and displayed conditions; the prose is restated.
Let $M_H=(\boldsymbol Y,\boldsymbol U,\mathbf M,P_U)$ and
$M_L=(\boldsymbol X,\boldsymbol E,\mathbf W,P_E)$ be linear
SCMs with graphs $G_H,G_L$. The theorem asserts
\[
\begin{split}
 &M_H\text{ is a linear }\mathbf T\text{-abstraction of }M_L\\
 &\quad\Longleftrightarrow\quad
 \text{for every topological order }\prec_H\text{ of }G_H,
 \text{ there is a topological order }\prec_L\text{ of }G_L\\
 &\hspace{42mm}\text{such that, for every }Y_i,Y_j\in\boldsymbol Y,
\end{split}
\]
\begin{align*}
 Y_i\prec_H Y_j&\quad\Longleftrightarrow\quad
 \Pi(Y_i)\prec_L\Pi(Y_j), &&\text{[source Eq.~(17)]}\\
 \mathbf W_{ij}s_j&=m_{ij}t_i. &&\text{[source Eq.~(18)]}
\end{align*}
Here $\Pi(Y_j)$ is the source's concrete block, $t_j$ is its column
of abstraction coefficients, and
$s_j=(I-\mathbf W_{jj})^{-1}t_j$ is its column of exogenous coefficients.
The notation $\mathbf W_{ij}$ refers to the block in source Eq.~(14).
The source assumes acyclicity, causal sufficiency, faithfulness, and no
cancellation of concrete-variable effects through the abstraction mapping
(Section~2). It requires consistency for every hard intervention and every
context, not only for interventions on complete relevant sets
(Section~2, Eq.~(4), and Definition~1).

\paragraph{The real-sum example.}
Take independent noises $E_1,E_2\sim\operatorname{Laplace}(0,1)$ with
declared context space $\mathbb R^2$. Define
\[
 M_L:\quad X_1=E_1,\quad X_2=E_2;
 \qquad M_H:\quad S=U;
 \qquad \tau(x_1,x_2)=x_1+x_2.
\]
The high-level context space is $\mathbb R$. Give $U$ the law of
$E_1+E_2$. Both levels allow all hard interventions.
We check the standing assumptions and every condition on the right-hand
side of the theorem.

\begin{enumerate}
\item \textbf{Linear acyclic models and independent noises.}
The structural matrices are $\mathbf W=0_{2\times2}$ and
$\mathbf M=0_{1\times1}$. Both graphs are edgeless.
The low-level noises are independent; there is only one high-level noise.
Thus both models are causally sufficient. The choice of Laplace noise
also shows that the example does not depend on Gaussian noise.

\item \textbf{Faithfulness and no cancellation.}
The low-level distribution has exactly the independence
$X_1\perp X_2$ required by its edgeless graph. The single-variable
high-level graph has no nontrivial conditional independence to test.
Each micro-variable contributes to $\tau$ with coefficient $+1$,
and there is no other directed path whose effect could cancel it.
Thus the source's no-cancellation assumption also holds.

\item \textbf{Surjective linear abstraction mapping and compatible contexts.}
The abstraction matrix is $\mathbf T=(1,1)^\top$, of rank one,
and $\tau(0,s)=s$ for every real $s$.
The map $\gamma(e_1,e_2)=e_1+e_2$ is surjective and gives observational
consistency. The chosen law of $U$ is exactly $\gamma_\#P_E$.
Hence the example does not rely on a mismatch between the noise laws.

\item \textbf{The stated intervention domain and all macro-interventions.}
For all real $a,b$, the intervention mapping is
\[
\begin{array}{c|c|c}
 i & \tau(\operatorname{Rst}(V_L,i)) & \omega_\tau(i)\\ \hline
 \varnothing & \mathbb R & \varnothing\\
 X_1\leftarrow a & a+\mathbb R=\mathbb R & \varnothing\\
 X_2\leftarrow b & \mathbb R+b=\mathbb R & \varnothing\\
 (X_1,X_2)\leftarrow(a,b) & \{a+b\} & S\leftarrow a+b
\end{array}
\]
Every low-level hard intervention is therefore in $\Itau$.
Every high-level intervention $S\leftarrow s$ has the implementation
$(X_1,X_2)\leftarrow(0,s)$.

\item \textbf{The block-order condition, source Eq.~(17).}
There is one concrete block $\Pi(S)=\{X_1,X_2\}$.
Indeed the reduced-form matrices are $\mathbf F=I_2$ and $\mathbf G=1$,
so the exogenous coefficients are
$\mathbf F\mathbf T\mathbf G^{-1}=(1,1)^\top$, with both entries nonzero.
The high-level graph has one topological order. Either order of
$X_1,X_2$ is valid for the low-level graph, and there is no pair of
distinct blocks to order. For the repeated pair $(S,S)$, both strict
order statements are false. Hence Eq.~(17) holds for every pair.

\item \textbf{The matrix condition, source Eq.~(18).}
The only block has
\[
 t_1=\begin{pmatrix}1\\1\end{pmatrix},\qquad
 s_1=(I-\mathbf W_{11})^{-1}t_1=t_1,
 \qquad
 \mathbf W_{11}s_1=\begin{pmatrix}0\\0\end{pmatrix}
 =m_{11}t_1.
\]
Thus even the diagonal instance of the printed condition holds.
If Eq.~(18) is read only for distinct blocks, as in the source proof,
there is no such pair and the condition still holds.
\end{enumerate}

\paragraph{Why the sufficiency conclusion fails.}
Any context map that could give exact abstraction must first give
observational consistency. Since $M_H(u)=u$, this forces
$\gamma(e)=e_1+e_2$ at every context. Under $X_1\leftarrow a$,
\[
 \tau(M_L^{X_1\leftarrow a}(e))=a+e_2,
 \qquad
 M_H^{\omega_\tau(X_1\leftarrow a)}(\gamma(e))
 =M_H^{\varnothing}(\gamma(e))=e_1+e_2.
\]
For example, $a=1$ and $e=(0,0)$ give $1\ne0$.
More generally, the identity fails whenever $e_1\ne a$, which occurs
with probability one for each fixed $a$. Thus this is not an issue confined
to a single zero-probability context. No alternative context map can resolve
the failure, because the empty intervention already fixes that map.
The distributions also differ: $\operatorname{Var}(a+E_2)=2$, whereas
$\operatorname{Var}(U)=4$.
The models satisfy the theorem's right-hand side and standing assumptions,
but they do not satisfy its $\mathbf T$-abstraction conclusion.

\paragraph{Clarifying the intervention domain.}
The singleton intervention maps to the empty intervention for exactly the
same reason as in the XOR example: its state-cylinder image is the full
macro-range. In the linear example it changes the represented solution;
in the binary example some such intervention must change it in every
recursive model with the given signature.
Here again $B_0=\varnothing$, $R_S=\{X_1,X_2\}$, and
\[
 \Jtau=\Jrel
 =\{\varnothing\}\cup
 \{(X_1,X_2)\leftarrow(a,b):a,b\in\mathbb R\}.
\]
On this restricted domain the given real-sum models are exact abstractions
with the same context map and noise laws. The source's sufficiency proof
in Appendix~B.14 checks interventions on complete relevant sets and misses
the single-variable interventions above. The results below state precisely
which sufficiency claim is recovered by restricting the domain.
In the clarified matrix criterion, $W_{ij}s_j=m_{ij}t_i$ concerns distinct
blocks $i<j$; $s_j$ already accounts for internal edges $W_{jj}$.

\begin{lemma}[$\Jrel$ for a block-linear abstraction mapping]
\label{lem:linear-relevant-domain}
Let $P_1,\ldots,P_m$ be disjoint micro-blocks, and
$\tau_j(x)=t_j^\top x_{P_j}$ with $t_j\ne0$. Put
$R_j=\{a\in P_j:(t_j)_a\ne0\}$. On real Cartesian spaces,
\[
 \Jrel=\{(R_K\leftarrow a):K\subseteq[m],\ a\in\mathbb R^{R_K}\},
 \qquad
 \omega_\tau(R_K\leftarrow a)=(K\leftarrow\tau_K(a)).
\]
\end{lemma}
\begin{proof}
A linear coordinate $\tau_j$ is constant on a micro-cylinder if and only if
every coordinate in $R_j$ has been assigned. Otherwise its image
is all of $\mathbb R$. Disjointness makes the joint image the product
of these individual images. Hence every micro-intervention is canonical,
with target set $K=\{j:R_j\subseteq\supp(i)\}$. Membership in
$\Jrel$ additionally requires $\supp(i)\subseteq R_K$, forcing
$\supp(i)=R_K$. The reverse inclusion is immediate.
\end{proof}

\begin{theorem}[Exact block criterion on $\Jrel$]
\label{thm:linear-block-repair}
Consider real linear SCMs
$X=W^\top X+E$ and $Y=M^\top Y+U$.
Partition the microvariables into disjoint blocks $P_1,\ldots,P_m$,
with $W_{ij}=0$ for $i>j$, each $W_{jj}$ acyclic, and $M$ strictly
upper triangular. Let $T=\operatorname{diag}(t_1,\ldots,t_m)$,
where $t_j\ne0$ and zero entries within $t_j$ are allowed. Define
\[
 s_j=(I-W_{jj})^{-1}t_j,\qquad
 S=\operatorname{diag}(s_1,\ldots,s_m),\qquad
 \gamma(e)=S^\top e.
\]
Then exact consistency on the entire $\Jrel$ with this context map
holds if and only if
\begin{equation}
 W_{ij}s_j=m_{ij}t_i\qquad(1\le i<j\le m).
 \label{eq:linear-block-repair}
\end{equation}
The abstraction mapping and context map are surjective. If the noises $E_a$
are independent and $P_U=\gamma_\#P_E$, the macro-noises are independent and the
corresponding distributional identities also hold.
\end{theorem}

\begin{proof}
Each $s_j$ is nonzero because $I-W_{jj}$ is invertible. Hence the
abstraction mapping and context map are both surjective. For sufficiency, take any
$i=(R_K\leftarrow a)\in\Jrel$, fix a context $e$, and write its
micro-solution blockwise as $x_j$. Put $y_j=t_j^\top x_j$.
For $j\in K$, the cylinder identity gives the required macro-value.
For $j\notin K$, no coordinate of $P_j$ was assigned: ignored coordinates
are excluded from $\Jrel$. Consequently
\[
 x_j=(I-W_{jj}^\top)^{-1}
 \left(\sum_{i<j}W_{ij}^\top x_i+e_j\right),
\]
and therefore
\[
 y_j=\sum_{i<j}x_i^\top W_{ij}s_j+e_j^\top s_j
     =\sum_{i<j}m_{ij}y_i+\gamma_j(e).
\]
These are the macro-equations left unchanged by the intervention.
The acyclic macro-model has a unique solution, which proves consistency
for every intervention in $\Jrel$.

For necessity, use the empty intervention, which belongs to $\Jrel$.
Because the contexts range over $\mathbb R^n$, observational consistency
is the matrix identity
\[
 T^\top(I-W^\top)^{-1}=(I-M^\top)^{-1}S^\top,
 \quad\text{equivalently}\quad T(I-M)=(I-W)S.
\]
Its off-diagonal $(i,j)$ block is
$-m_{ij}t_i=-W_{ij}s_j$; its diagonal block holds by definition of
$s_j$. Finally, if the micro-noises are independent, the disjoint input
blocks of $S$ make the macro-noises independent. Pushing forward the context law
gives the distributional identities.
\end{proof}

This theorem clarifies the sufficiency claim on $\Jrel$ under these block assumptions.
Under those assumptions, it also gives an equivalence
for the induced blockwise context map. Variables downstream of all
represented blocks can be added without changing the result. The theorem
does not show that every abstraction on a restricted domain has disjoint,
ordered noise blocks.

\paragraph{Why $\Jtau$ does not suffice when $B_0$ is nonempty.}
Take the faithful chain
$A=E_A$, $B=A+E_B$, $C=B+E_C$, with independent standard Gaussian
noises, and abstraction mapping $\tau(a,b,c)=(b,c)$. Use blocks $P_1=\{A,B\}$,
$P_2=\{C\}$, $t_1=(0,1)^\top$, $t_2=1$,
$s_1=(1,1)^\top$, $s_2=1$, and macro-model
$Y_1=U_1$, $Y_2=Y_1+U_2$, with
$(U_1,U_2)=(E_A+E_B,E_C)$. The nontrivial cross-block condition is
$W_{12}s_2=(0,1)^\top=t_1$.
Here $B_0=\{A\}$, so $A\leftarrow a$ belongs to $\Jtau$ and
its image under $\omega_\tau$ is the empty intervention. Its represented
solution is $(a+e_B,a+e_B+e_C)$ instead of
$(e_A+e_B,e_A+e_B+e_C)$. Thus the matrix conditions do not ensure
$\Jtau$ consistency. The smaller domain $\Jrel$ contains exactly the
interventions on $B,C$ and satisfies the preceding theorem.

\subsection{The intervention domain in the published linear examples}
\label{sec:published-linear-examples}

Section~2 of \citet{massidda2024learning} uses full hard interventions,
the cylinder-image definition of $\omega_\tau$, and pointwise consistency
(their Eq.~(4), p.~2488). Their Definition~1 requires strong abstraction.
The following calculations show why their Examples~1, 3, and~5 require
a smaller intervention domain. They concern the stated definitions and
examples, rather than the learning method on a smaller domain.
For any fixed context $e$, consistency implies
\[
 \omega_\tau(i)=\omega_\tau(i')
 \quad\Longrightarrow\quad
 \tau(M_L^i(e))=\tau(M_L^{i'}(e)).
\]
Each example violates this implication before composition is tested.

\paragraph{Example 1: an omitted variable affects retained variables.}
Their Eq.~(10) and Appendix~B.5, Eqs.~(52)--(54), specify
\[
 \begin{aligned}
 X_1&=E_1,& X_2&=X_1+E_2,& X_3&=-X_1+E_3,\\
 X_4&=X_2+X_3+E_4,& X_5&=X_1+X_4+E_5,
 \end{aligned}
 \qquad \tau(x)=(x_1,x_4,x_5).
\]
Since $X_2$ is omitted, $\omega_\tau(X_2\leftarrow a)=\varnothing$
for every $a$. At $e=(1,1,1,1,1)$,
\[
 \begin{aligned}
 M_L(e)&=(1,2,0,3,5),
 &\tau(M_L(e))&=(1,3,5),\\
 M_L^{X_2\leftarrow3}(e)&=(1,3,0,4,6),
 &\tau(M_L^{X_2\leftarrow3}(e))&=(1,4,6).
 \end{aligned}
\]
The represented outcomes differ despite the same empty high-level
intervention. The example relaxes faithfulness, but consistency is
still required. Here $X_2\in B_0$, so $\Jtau$ retains this intervention
and $\Jrel$ removes it. On $\Jrel$, the published high-level model
$Y_1=U_1$, $Y_2=U_2$, $Y_3=Y_1+Y_2+U_3$ does satisfy consistency
with $\gamma(e)=(e_1,e_2+e_3+e_4,e_5)$: substituting the unassigned
low-level equations gives these high-level equations, and assignments
of $X_1,X_4,X_5$ directly fix their corresponding outputs.

\paragraph{Example 3: an omitted intermediate variable.}
For this calculation, label the six nodes in the source's diagram
(p.~2491) as $X_1,\ldots,X_6$ in the order upper left, lower left,
upper middle, upper right, lower middle, lower right. Its edges are
\[
 X_1\to X_3\to X_4\to X_5\to X_6,\qquad X_2\to X_5.
\]
The indicated relevant sets give an abstraction mapping of the form
\[
 \tau(x)=(c_1x_1,c_2x_2,c_4x_4+c_6x_6),
 \qquad c_1c_2c_4c_6\ne0.
\]
In particular, the third relevant set has two variables.
The last structural equation is $X_6=w_{56}X_5+E_6$, with
$w_{56}\ne0$. Since $X_5$ is omitted and $X_4$ is its ancestor,
\[
 \begin{aligned}
 \omega_\tau(X_5\leftarrow a)
 &=\omega_\tau(X_5\leftarrow a')=\varnothing,\\
 \tau_3(M_L^{X_5\leftarrow a}(e))
 -\tau_3(M_L^{X_5\leftarrow a'}(e))
 &=c_6w_{56}(a-a')\ne0\quad(a\ne a').
 \end{aligned}
\]
These interventions belong to $\Jtau$ because $X_5\in B_0$;
they are excluded by $\Jrel$. There is also an aggregation issue:
assigning the last node $X_6$ alone has empty high-level image but
changes the third output. Both restricted domains exclude that
intervention. Thus $\Jtau$ addresses the latter issue but not the
omitted intermediate variable.

\paragraph{Example 5: two sums.}
Equation~(19) specifies $\tau(x)=(x_1+x_2,x_3+x_4)$.
Both models claimed to abstract in the example have
$X_1=E_1$ and $X_2=X_1+E_2$. Therefore
\[
 \omega_\tau(X_2\leftarrow a)=\varnothing,\qquad
 \tau_1(M_L^{X_2\leftarrow a}(e))=e_1+a.
\]
Two distinct values of $a$ contradict consistency. Using the displayed
coefficients and $e=(1,1,1,1)$, both models give
\[
 \tau(M_L(e))=(3,5),\qquad
 \tau(M_L^{X_2\leftarrow3}(e))=(4,6).
\]
Here $B_0=\varnothing$. Both restricted domains remove the intervention
used above. The block-matrix criterion of
Theorem~\ref{thm:linear-block-repair} applies on this smaller domain.

\section{Nonlinear abstraction learning}\label{app:learning}
This experiment learns an abstraction mapping from labeled states. It studies the training constraints supplied by intervention composition; it does not fit a pair of SCMs. The input-pair assignment is available to every method.

\subsection{Target mapping and data}
Write $x=((a_j,b_j))_{j=1}^m$. The pooling weights in Section~\ref{sec:application} are $w_{\theta,j}(x)=\sigma(g_{\theta,j}(x))$, where $\sigma(t)=(1+e^{-t})^{-1}$. The target uses the same formula with
\[
 g_j^*(x)=0.6\sin(a_j+0.5b_j)+0.35(a_j-b_j)+\beta_j,
 \qquad (\beta_1,\ldots,\beta_4)=(-0.7,-0.2,0.2,0.7).
\]
Each output depends only on its own pair. To draw inputs, independently sample a shared vector $u\sim N(0,I_2)$ and vectors $\epsilon_j\sim N(0,I_2)$, and set
\[
 (a_j,b_j)=\sqrt{\rho}\,u+\sqrt{1-\rho}\,\epsilon_j.
\]
Thus each pair has distribution $N(0,I_2)$, and matching coordinates in different pairs have correlation $\rho$. The main setting has $m=4$, 64 labeled training states, and $\rho=0.95$. Each development seed has 1,024 additional labeled validation states at the training correlation. Independent-pair testing uses $\rho=0$ and 8,192 new states. The labels are the target mapping's outputs. Training, validation, and test draws use separate random generators.

Each learned gate is a two-layer network with a tanh hidden layer. A gate that can read all $2m$ inputs has width 24. In the Constructive model, each gate has width 24 and reads only its own pair. With four outputs, this gives 388 parameters, compared with 964 for the unrestricted model. Training uses Adam and prediction MSE. All unrestricted methods share initialization and labeled data for each seed.

\subsection{Canonical interventions and the training constraint}\label{app:learning-interventions}
For a set $K$ and values $c_k$, consider
\[
 i=((a_k,b_k)\leftarrow(c_k,c_k))_{k\in K}.
\]
Every gate lies strictly between zero and one. Assigning $(c_k,c_k)$ therefore fixes output $k$ to $c_k$, regardless of all other inputs. Conversely, to realize any remaining output vector, assign each remaining pair two copies of its desired value. Hence the cylinder image is exactly the high-level cylinder for $Y_K\leftarrow c_K$. This proves surjectivity and full high-level intervention coverage for every parameter value. Both coordinates in pair $k$ are relevant to output $k$: changing either coordinate from an equal pair makes the output lie strictly between the unequal entries. The intervention therefore belongs to both $\mathcal J_{\tau_\theta}$ and $\mathcal J_{\tau_\theta}^{\mathrm{rel}}$.

Let $(V_L\leftarrow x')=i\circ(V_L\leftarrow x)$. The target outputs are already fixed correctly. The remaining composition equalities are
\[
 \tau_{\theta,j}(x')=\tau_{\theta,j}(x),\qquad j\notin K.
\]
Equation~\eqref{eq:learning-comp-loss} averages the squared discrepancy over all untargeted outputs. For $m$ outputs and one targeted pair, its denominator is $B(m-1)$ and the prediction term in Equation~\eqref{eq:learning-total-loss} has denominator $mN$. Output Comp uses learning rate $0.01$, $\lambda=1$, and 128 fresh constraints per step. Gradients pass through both output evaluations.

\subsection{Controls, selection, and evaluation}\label{app:learning-evaluation}
Controls include ordinary supervised learning, L1, weight decay, a Jacobian penalty, label augmentation, and the Constructive model. The Jacobian control penalizes derivatives of $\tau_{\theta,j}$ with respect to inputs outside output $j$'s own pair:
\[
 \mathcal L_{\mathrm{Jac}}(\theta)
 =\frac{1}{2Bm(m-1)}\sum_{r=1}^{B}\sum_{j=1}^{m}
   \sum_{\ell\notin\{2j-1,2j\}}
   \left(\frac{\partial\tau_{\theta,j}}{\partial x_\ell}
         (x^{(r)})\right)^2.
\]
Label augmentation uses the known target value of a diagonal-pair assignment and the constructive target's unchanged outputs. It uses the existing labels and operation semantics. All methods receive the same input-pair information.

The original search evaluated 478 configurations at development seed 10, varying the loss, penalty strength, learning rate, constraint sampling, and target size. Shortlisted configurations received 140 further runs at seeds 11 and 12 with 1,000- and 3,000-step budgets. Two selection rules used validation prediction MSE alone or its sum with output composition MSE, computed on 1,024 independent Gaussian states for each target mode (one pair, a nonempty proper subset, or all but one pair). Both rules selected the same configuration within each reported method. The broader validation search favored a different parameterization of the penalty. We report Output Comp because it directly penalizes the composition equality.

Final configurations were fixed before evaluating test outcomes. The reported setting uses seeds 100--107. The two selection-rule labels reuse the same runs and are not separate replications.

To evaluate every fitted model, we reuse $\mathcal L_{\mathrm{Jac}}$ above on one fresh set of $B=8{,}192$ states with independent input pairs ($\rho=0$, sampling seed $9{,}100{,}000$). Only the Jacobian control optimizes this penalty during training. Each training seed yields one score, averaged over these states, four outputs, and six coordinates outside each output's own pair. We report the mean and sample standard deviation of the eight scores. Each coordinate is relevant to its own output in this family. A nonzero partial derivative of a different output with respect to that coordinate therefore witnesses overlap of their relevant sets. Small scores indicate weak average sensitivity on the tested states.

\begin{table}[!ht]
\centering\small
\setlength{\tabcolsep}{5pt}
\begin{tabular}{@{}lrrrr@{}}
\toprule
Method & Prediction MSE ($10^{-4}$) & Test Jacobian ($10^{-6}$) & Parameters & Steps \\
\midrule
Unconstrained & $55.199 \pm 6.252$ & $429 \pm 46.7$ & 964 & 3000 \\
L1 & $11.398 \pm 5.096$ & $51.3 \pm 27.4$ & 964 & 3000 \\
Weight decay & $39.986 \pm 5.001$ & $168 \pm 40.7$ & 964 & 3000 \\
Output Comp & $3.777 \pm 1.764$ & $1.52 \pm 0.443$ & 964 & 3000 \\
Label augmentation & $8.727 \pm 2.533$ & $46.9 \pm 14.2$ & 964 & 3000 \\
Jacobian penalty & $2.406 \pm 1.323$ & $0.264 \pm 0.0825$ & 964 & 3000 \\
Constructive & $1.554 \pm 0.622$ & $0 \pm 0$ & 388 & 3000 \\
\bottomrule
\end{tabular}
\caption{Selected methods in the main setting. Both metrics are means $\pm$ sample standard deviations across eight training seeds. All methods use 64 training labels and the same known pair assignment; tuning also uses 1,024 labeled validation states per development seed.}
\label{tab:learning-all}
\end{table}

\paragraph{Interpretation and cost.}
All methods receive known pair assignments. The comparison measures the effect of sampled composition constraints, with ordinary regularization and explicit constructivity as controls. Sampled errors do not certify exact constructivity.

Output Comp evaluates 960,000 training examples over 3,000 steps, counting repeated states. The Jacobian method evaluates 576,000 examples and performs 12,000 additional input-gradient passes. These costs exclude development search. All reported methods use 3,000 training steps.

\begingroup
\section{No-cancellation and constructivity}\label{app:no-cancellation}
\citet[Section~2]{massidda2024learning} impose no cancellation in the composition of the abstraction mapping and the low-level model. We explore this route through a sufficient nonlinear formulation in terms of private-noise effects.

\subsection{A sufficient condition}
Let $(M_H,\mathcal I_H^*)$ be a $\tau$-abstraction of $(M_L,D)$ under Section~\ref{sec:setting}, with $\varnothing\in D$. In particular, both models are acyclic and Equation~\eqref{eq:consistency} holds for every context with the same context map. Assume the low-level context space is a product of private exogenous blocks $E_r$ and any remaining exogenous inputs, where $E_r$ appears directly only in the equation for $X_r$. Dependence on $E_r$ means that varying this block alone can change the output; no distributional independence assumption is needed.

\paragraph{Condition E.}
Each high-level variable has a singleton intervention with an allowed implementation fixing its entire relevant set:
\[
 \forall j\ \exists a_j\in\cY_j,\ i_j\in D:\qquad
 R_j\subseteq\supp(i_j),\qquad \wt(i_j)=(Y_j\leftarrow a_j).
\]
The \emph{global no-cancellation requirement} is that $\tau_j\circ M_L$ depends on $E_r$ whenever $r\in R_j$. It requires each directly relevant variable's private-noise effect to survive in the represented reduced-form output.

\begin{proposition}[A no-cancellation sufficient condition]\label{prop:private-noise}
Under the preceding setup, Condition~E and the global no-cancellation requirement imply that $\tau$ is constructive.
\end{proposition}
\begin{proof}
Suppose $r\in R_j\cap R_k$ for $j\ne k$. By high-level acyclicity, exchange $j,k$ if necessary so that $Y_j$ is not an ancestor of $Y_k$. Choose $i_j$ from Condition~E. Intervening on $Y_j$ leaves $Y_k$ unchanged, so consistency for $i_j$ and $\varnothing$ gives
\[
 \tau_k(M_L^{i_j}(e))=\tau_k(M_L(e))\qquad\text{for every }e.
\]
But $i_j$ fixes $X_r$, removing the only direct occurrence of $E_r$. Low-level acyclicity makes the intervened solution invariant to $E_r$, whereas the right-hand side depends on it by no-cancellation. This is a contradiction.
\end{proof}

For a linear mapping on real Cartesian spaces, fixing an output requires fixing every input with a nonzero coefficient, so high-level intervention coverage implies E. The same argument applies to a differentiable mapping on a product of open intervals if every relevant partial derivative is everywhere nonzero: an unfixed relevant coordinate would prevent the output from being constant on the intervention's cylinder. This derivative condition ensures E but does not itself exclude cancellation in $\tau\circ M_L$.

\subsection{Scope of the assumptions}
Theorem~\ref{thm:universality} allows dependence on other inputs to disappear at equal-pair assignments. Yet its low-level reduced form is $M_L(e)=e$, so every relevant private-noise effect survives. By Proposition~\ref{prop:private-noise}, E must fail whenever $\tau_G$ is non-constructive. Conversely, E holds in Example~\ref{ex:overlapping-sums}, but the shared variable's noise cancels:
\[
 X_2=E_2,\qquad X_3=E_3-X_2,\qquad
 \tau_2(M_L(e))=X_2+X_3=E_3.
\]
That example is non-constructive and consistent on its restricted domain. Thus neither of the two requirements can simply be omitted.

A simple nonlinear obstruction to E is the gain mapping $\tau(x,g,b)=(x,gx+b)$, with outputs $A=X$ and $Y=GX+B$. The intervention $(G,B)\leftarrow(0,y)$ maps to $Y\leftarrow y$, leaving $A$ unrestricted, and belongs to both restricted domains. However, fixing all of $R_Y=\{X,G,B\}$ also fixes $A$, so E fails for $Y$. Taking low-level roots $X=E_X$, $G=E_G$, and $B=E_B$ on context space $\R^3$ preserves every relevant private-noise effect.

No-cancellation has a genericity motivation in freely parameterized linear models. A private-noise coefficient in $\tau\circ M_L$ is a polynomial in the coefficients; if it is not identically zero, its zero set is Lebesgue-null. This parallels the genericity argument for linear faithfulness \citep{meek1995strong}. Such reasoning does not by itself justify E or private-noise preservation in arbitrary nonlinear models. In particular, a relevant deterministic variable with no effective private noise cannot satisfy the global requirement. Deterministic hidden activations in neural models illustrate why this matters for mechanistic interpretability \citep[Section~2]{JMLR:v26:23-0058}. These sufficient conditions therefore add substantive restrictions beyond smoothness or full-rank Jacobians.

\subsection{A conditional necessary-and-sufficient formulation}
One can weaken the global requirement by imposing it only on shared relevant variables:
\begin{equation}
 \begin{gathered}
 \forall j\ne k,\ \forall r\in R_j\cap R_k:\qquad
 \tau_j\circ M_L\ \text{and}\ \tau_k\circ M_L
 \ \text{both depend on }E_r.
 \end{gathered}
 \label{eq:overlap-no-cancellation}
\end{equation}
\begin{proposition}[A conditional equivalence]\label{prop:conditional-no-cancellation}
Under the setup above and Condition~E, $\tau$ is constructive if and only if Equation~\eqref{eq:overlap-no-cancellation} holds.
\end{proposition}
\begin{proof}
If $\tau$ is constructive, every $R_j\cap R_k$ is empty, so the condition holds vacuously. Conversely, any shared $r$ gives the contradiction in Proposition~\ref{prop:private-noise}: that proof uses no-cancellation only for a shared variable and the untargeted output.
\end{proof}
The implication from constructivity is therefore vacuous: there is no shared relevant variable to which the requirement applies. This does not establish necessity of the global no-cancellation assumption. The equivalence has a different role from Theorem~\ref{thm:equivalence}, whose necessary direction establishes preservation of intervention composition.\par
\endgroup

\end{document}